\PassOptionsToPackage{table}{xcolor}

\documentclass[a4paper,fleqn]{cas-dc}

\usepackage[authoryear]{natbib}
\usepackage{enumitem}
\usepackage{courier}
\usepackage{booktabs}
\usepackage{tabularx}
\usepackage{array}
\usepackage{algorithm}
\usepackage{algpseudocode}

\definecolor{modelgray}{gray}{0.90}
\newsavebox{\notationtablebox}

\ExplSyntaxOn

\NewDocumentCommand \inlineauthoremail { }
  {
    \bool_if:NTF \g_stm_nologo_bool
      { \textit{Emails:}\c_space_token }
      { \raisebox{-0.6pt}{\includegraphics[height=8pt]{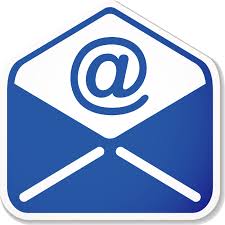}}\c_space_token }
    \begin{tabular}[t]{@{}l@{}}
      \seq_use:Nn \g_stm_ead_seq { \\ { \ttfamily \hspace*{-1.2em} } }
    \end{tabular}{\ttfamily\kern1.2em} 
  }
\ExplSyntaxOff

\def\tsc#1{\csdef{#1}{\textsc{\lowercase{#1}}\xspace}}
\tsc{WGM}
\tsc{QE}
\tsc{EP}
\tsc{PMS}
\tsc{BEC}
\tsc{DE}

\DeclareRobustCommand{\starmark}{\ensuremath{*}}
\DeclareRobustCommand{\qwenicon}{%
  \raisebox{-0.20em}[0pt][0pt]{\includegraphics[height=1.0em]{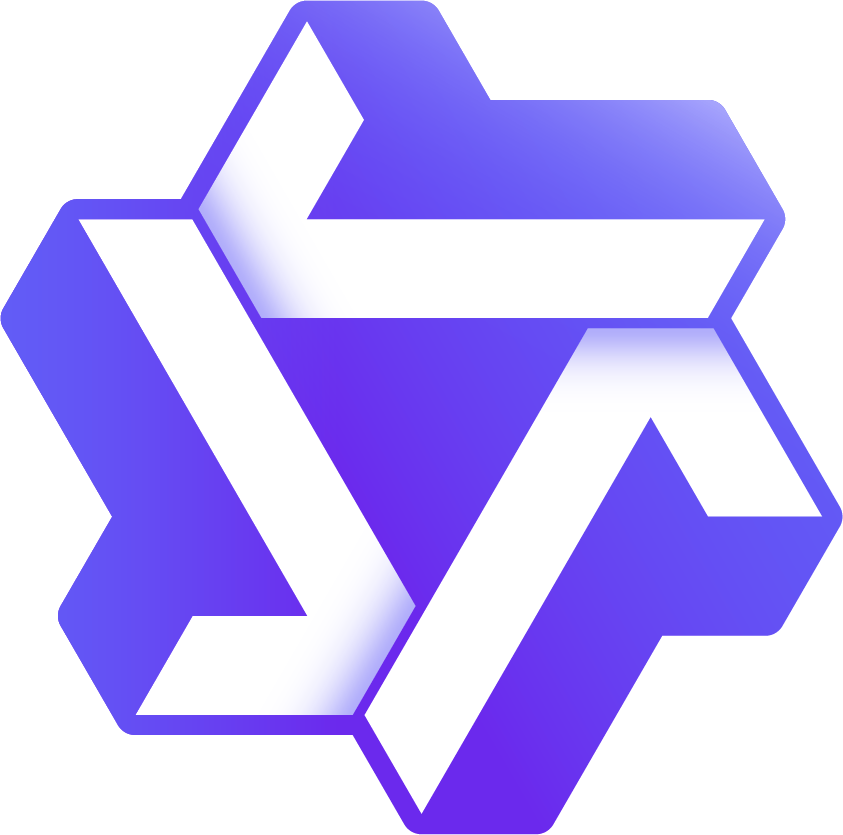}}%
}

\begin{document}
\let\WriteBookmarks\relax
\def\floatpagepagefraction{1}
\def\textpagefraction{.001}
\shorttitle{Reinforcing Multi-Dimensional Summarization via Global-to-Local Advantage Redistribution for Fine-Grained Credit Assignment}
\shortauthors{Weixiao Zhou et~al.}

\title [mode = title]{Reinforcing Multi-Dimensional Summarization via Global-to-Local Advantage Redistribution for Fine-Grained Credit Assignment}

\author[1]{Weixiao Zhou}
\ead{wxzhou@buaa.edu.cn}
\author[1]{Xianfu Cheng}
\author[1]{Zhoujun Li}
\author[2]{Feifei Zhai}
\fnmark[\starmark]
\ead{zhaifeifei@blcu.edu.cn}

\affiliation[1]{
  organization={State Key Laboratory of Complex \& Critical Software Environment, Beihang University},
  citysep={},
  city={Beijing},
  postcode={100191},
  country={China}
}

\affiliation[2]{
  organization={School of Information Science, Beijing Language and Culture University},
  citysep={},
  city={Beijing},
  postcode={100083},
  country={China}
}

\nonumnote{%
  \textsuperscript{\starmark}\,Corresponding author\quad\inlineauthoremail%
}


\begin{abstract}
\noindent Text summarization aims to condense a source input into a brief summary whose quality is inherently multi-dimensional. Although modern large language models can produce fluent and coherent summaries, they still struggle to satisfy the requirements of completeness, conciseness, and faithfulness simultaneously. Reinforcement learning offers a way to optimize multi-dimensional summarization by turning feedback on these quality aspects into a reward signal. However, existing approaches (e.g., GRPO) typically use this feedback only at the summary level, without distinguishing the contributions of different parts of a summary. Several efforts mitigate this limitation through fine-grained credit assignment but require training an auxiliary critic or process reward model. In this study, we introduce SumPO, a global-to-local policy optimization method for multi-dimensional summarization. SumPO uses a bidirectional fact-checking framework to construct a global reward for completeness, conciseness, and faithfulness and then reuses the structured fact-level judgments to compute each sentence's exact Shapley contribution. Based on these contributions, SumPO redistributes the native GRPO advantage across summary sentences to achieve fine-grained credit assignment. This attribution requires no additional evaluator calls or auxiliary process reward or value models. We evaluate SumPO on four document and dialogue summarization datasets using Qwen3.5-4B and -9B. Experiments show that SumPO achieves better multi-dimensional summarization performance than GRPO in all eight model-dataset settings. We also find that redistribution strength affects summary quality. Partial redistribution yields relatively balanced gains in completeness and conciseness, whereas full redistribution further improves conciseness, often at the expense of completeness.
\end{abstract}

\maketitle

\definecolor{green}{RGB}{34,85,50}

\section{Introduction}
Text summarization aims to distill the key information from a source into a concise and faithful summary \citep{10.1145/3731445}. Despite the fluency and coherence of modern large language models (LLMs), they still struggle to satisfy three fundamental requirements: covering salient source information, excluding non-essential or redundant content, and avoiding unsupported claims \citep{zhou2026largescalemultidimensionalempiricalstudy,min-etal-2025-towards}. These requirements correspond to \textit{completeness}, \textit{conciseness}, and \textit{faithfulness}, respectively, and cannot be adequately captured by a single notion of similarity \citep{song-etal-2024-finesure,zhou-etal-2025-talking}. Conventional reference-based metrics, such as ROUGE \citep{lin-2004-rouge} and BERTScore \citep{zhang2020bertscoreevaluatingtextgeneration}, primarily measure lexical or semantic correspondence with reference summaries and provide limited diagnostic evidence about specific quality failures. NLI- and QA-based evaluators offer more targeted assessments but focus largely on factual consistency \citep{scialom-etal-2021-questeval,laban-etal-2022-summac,fabbri-etal-2022-qafacteval}. Prompt-based LLM evaluators support direct multi-dimensional assessment, but remain unstable, coarse-grained, and difficult to interpret \citep{liu-etal-2023-g,fu-etal-2024-gptscore}. More recently, fact-level evaluators have grounded judgments in explicit evidence from atomic facts \citep{min-etal-2023-factscore,tang-etal-2024-minicheck}, enabling fine-grained and interpretable evaluation across multiple dimensions \citep{song-etal-2024-finesure,zhou2026largescalemultidimensionalempiricalstudy}. Crucially, these multi-dimensional fact-level judgments can serve directly as supervision for summarization optimization, rather than merely as post-hoc evaluation.

Reinforcement learning provides a natural mechanism for exploiting such supervision. Early approaches mainly used sequence-level overlap metrics or combined saliency and entailment rewards \citep{paulus-etal-2018-deep,pasunuru-bansal-2018-multi}. Subsequent studies introduced learned quality functions, human preferences, question-answering feedback, and textual-entailment rewards \citep{bohm-etal-2019-better,NEURIPS2020_1f89885d,gunasekara-etal-2021-using-question,roit-etal-2023-factually}. More recently, summarization optimization has expanded to multiple dimensions. MDO \citep{ryu-etal-2024-multi} balances multiple objectives through minimum-dimension and gradient-projection strategies; FeedSum \citep{song-etal-2025-learning} converts fine-grained LLM judgments into supervision for preference optimization; and HVO \citep{11463162} integrates multiple evaluation dimensions into Group Relative Policy Optimization (GRPO) \citep{shao2024deepseekmathpushinglimitsmathematical} through hypervolume optimization. Despite increasingly sophisticated rewards, these methods still provide supervision primarily at the summary level. In particular, GRPO derives a single group-relative advantage $A_k$ from the global reward of each sampled summary and assigns it uniformly to all generated tokens ($A_{k,t}=A_k$). Consequently, richer multi-dimensional rewards can distinguish among summaries more precisely, but cannot identify which parts of a summary are responsible for its multi-dimensional quality.

\begin{figure*}[t]
\centering
\includegraphics[width=0.99999\textwidth]{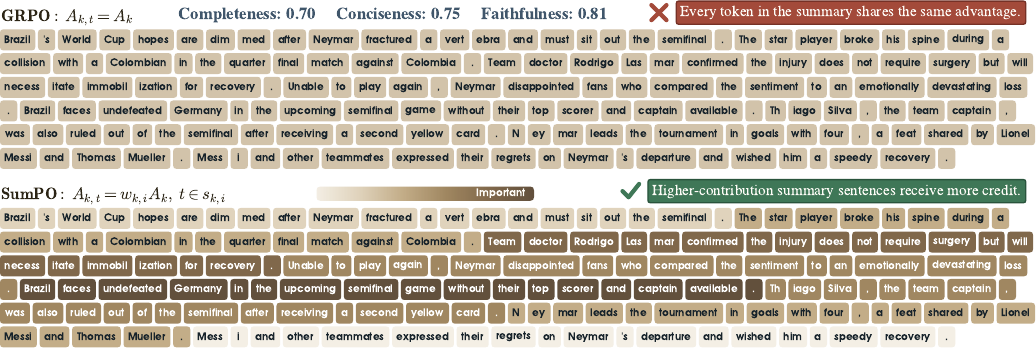}
\caption{Illustration of GRPO and SumPO credit assignment for the same summary. GRPO gives every token the same advantage, whereas SumPO assigns credit at the sentence level. Here, darker shading indicates stronger reinforcement.}
\label{fig:grpo_sumpo_credit_assignment}
\vspace{-10pt}
\end{figure*}

Credit assignment offers a direct remedy for uniform response-level supervision. MA-RLHF \citep{chai2025marlhfreinforcementlearninghuman} groups tokens into macro actions to shorten the credit horizon and uses a learned critic to estimate macro-action advantages. Fine-Grained RLHF \citep{NEURIPS2023_b8c90b65} trains reward models for different quality aspects and feedback granularities, while \citet{NEURIPS2023_4d4a3b6a} learn token-level guidance from sequence preferences. TLCR \citep{yoon-etal-2024-tlcr} derives continuous rewards from a learned token discriminator, and TRAC \citep{chen-xuan-qi-etal-2026-trac} trains a process reward model on token-level signals derived from sentence gains, attention weights, and a length penalty. RELC \citep{cao-etal-2024-enhancing} obtains span-level rewards from LLM critiques, whereas SCAR \citep{cao2025scarshapleycreditassignment} estimates segment-level contributions by repeatedly evaluating partial sequences. However, these approaches generally rely on learned critics, auxiliary reward or process models, or additional evaluator calls.

To address these limitations, we propose \textbf{SumPO} (\textbf{Sum}-marization \textbf{P}olicy \textbf{O}ptimization), a critic-free global-to-local policy optimization framework for multi-dimensional summarization. SumPO constructs a global reward for completeness, conciseness, and faithfulness through interpretable, atomic-level\footnote{An atomic fact is a short, self-contained information unit conveying a single factual claim \citep{liu-etal-2023-revisiting, chen-etal-2025-graphcheck}.} key-fact matching \citep{song-etal-2024-finesure} and summary-fact verification \citep{wan-etal-2024-acueval}. It then reuses the same structured fact-level judgments to compute exact sentence-level Shapley contributions to the global reward. As these judgments suffice to reconstruct the reward for any subset of summary sentences, this attribution requires no additional evaluator calls or auxiliary process reward or value models. Based on these contributions, SumPO redistributes the native GRPO advantage across summary sentences through verdict-aligned weighting and token-mass calibration. The former reinforces higher-contributing sentences more strongly when the global advantage is positive, as illustrated in Figure~\ref{fig:grpo_sumpo_credit_assignment}, and suppresses lower-contributing sentences more strongly when it is negative. The latter accounts for differences in sentence length to preserve the mean advantage across tokens within each summary. Thus, the global advantage determines whether to reinforce or suppress, while local contributions determine the relative strength of reinforcement or suppression for each sentence. We further introduce a mixing coefficient to control redistribution strength by interpolating between native GRPO and full redistribution.

We evaluate SumPO on four document and dialogue summarization datasets (i.e., CNNDM, GovReport, SAMSum, and MeetingBank) using Qwen3.5-4B and -9B. Under the same reward function and training configuration, SumPO achieves better overall multi-dimensional performance than GRPO in all eight model-dataset settings with both partial and full redistribution. Partial redistribution yields comparatively balanced completeness and conciseness gains, whereas full redistribution shifts the balance toward conciseness, often at the cost of completeness. Further analysis reveals that stronger redistribution produces summaries with fewer sentences but more matched key facts per sentence. These findings suggest that redistribution strength provides a means of controlling the trade-off between completeness and conciseness. Moreover, we conduct a meta-evaluation to assess the reliability of our experiments by examining the importance of extracted key facts, the stability of evaluation results, and the fact-level alignment with human judgments.

\vspace{-5pt}
\section{Background}

\vspace{3pt}
\noindent\textbf{Multi-Dimensional Summarization.}\quad Given a source input $x$, text summarization aims to generate a concise summary $y=(y_1,\ldots,y_T)$ that preserves the salient information in $x$. An autoregressive language model parameterized by $\theta$ defines the conditional probability of the summary as
\begin{equation}
\pi_\theta(y\mid x)
=
\prod_{t=1}^{T}
\pi_\theta(y_t\mid y_{<t},x).
\end{equation}

Summary quality is inherently multi-dimensional \citep{min-etal-2025-towards}. We focus on three core aspects\footnote{We exclude fluency and coherence because current language models perform well on these dimensions \citep{song-etal-2024-finesure,zhou2026largescalemultidimensionalempiricalstudy}.}:
\begin{itemize}
    \item \textbf{Completeness}: whether the summary captures all key content in the source input.
    \vspace{-3pt}
    \item \textbf{Conciseness}: whether the summary avoids non-salient information.
    \vspace{-3pt}
    \item \textbf{Faithfulness}: whether the summary is factually consistent with the source input.
\end{itemize}

\vspace{-3pt}
Accordingly, multi-dimensional summarization aims to improve these complementary aspects jointly.

\vspace{6pt}
\noindent\textbf{Group Relative Policy Optimization.}\quad GRPO \citep{Guo_2025} optimizes a policy without learning an additional critic model. Given an input $x$, the old policy $\pi_{\theta_{\mathrm{old}}}$ samples a group of $K$ responses $\{y_k\}_{k=1}^{K}$. Each response receives a reward $R_k=R(x,y_k)$. GRPO estimates its relative advantage by normalizing the rewards within the group:
\begin{equation}
A_k^{\mathrm{GRPO}}
=
\frac{R_k-\mu_R}{\sigma_R+\varepsilon_R},
\qquad
\mu_R=\frac{1}{K}\sum_{j=1}^{K}R_j,
\end{equation}
where $\sigma_R$ is the standard deviation of the group rewards and $\varepsilon_R$ is a small constant for numerical stability.

For token $t$ in the $k$-th response, the importance ratio is
\begin{equation}
r_{k,t}(\theta)
=
\frac{
\pi_\theta(y_{k,t}\mid y_{k,<t},x)
}{
\pi_{\theta_{\mathrm{old}}}(y_{k,t}\mid y_{k,<t},x)
}.
\end{equation}

The PPO-style clipped surrogate is defined as
\begin{equation*}
\refstepcounter{equation}%
\makebox[\linewidth][l]{%
\resizebox{0.93\linewidth}{!}{$\displaystyle
\mathcal J_{k,t}(A)
=
\min
\left[
r_{k,t}(\theta)A,\,
\operatorname{clip}
\left(
r_{k,t}(\theta),
1-\varepsilon,
1+\varepsilon
\right)A
\right].
$}%
\hfill\text{(\theequation)}%
}
\end{equation*}

The GRPO objective is then
\begin{equation*}
\refstepcounter{equation}%
\makebox[\linewidth][l]{%
\resizebox{0.93\linewidth}{!}{$\displaystyle
\mathcal L_{\mathrm{GRPO}}(\theta)
=
-\frac{1}{K}\sum_{k=1}^{K}\frac{1}{T_k}\sum_{t=1}^{T_k}
\left[
\mathcal J_{k,t}\!\left(A_k^{\mathrm{GRPO}}\right)
-\beta D_{\mathrm{KL},k,t}
\right],
$}%
\hfill\text{(\theequation)}%
}
\end{equation*}
where $T_k$ is the number of loss-bearing tokens in $y_k$, $\varepsilon$ is the clipping coefficient, $\beta$ controls KL regularization, and $D_{\mathrm{KL},k,t}$ denotes the token-level estimate of $D_{\mathrm{KL}}[\pi_\theta\|\pi_{\mathrm{ref}}]$, with $\pi_{\mathrm{ref}}$ denoting the reference policy.

GRPO assigns the same sequence-level advantage to every token in a response:
\begin{equation}
A_{k,t}^{\mathrm{GRPO}}=A_k^{\mathrm{GRPO}},
\qquad t=1,\ldots,T_k.
\end{equation}

Consequently, GRPO lacks the fine-grained credit signals needed to distinguish the contributions of different parts of the response to the reward.

\vspace{-5pt}
\section{Methodology}
\label{sec:methodology}
\begin{figure*}[pos=t,abovecap=-8pt]
\centering
\includegraphics[width=0.99999\textwidth]{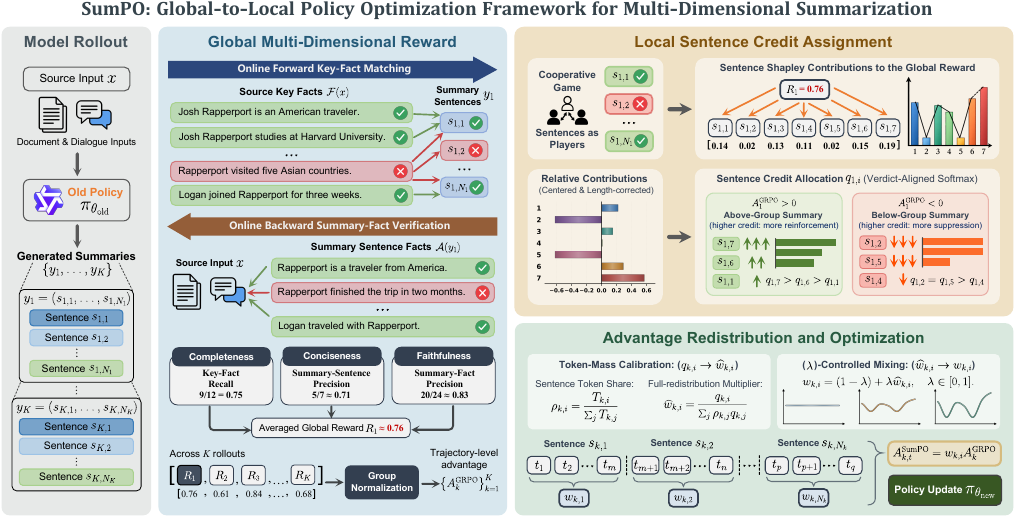}
\caption{Schematic illustration of the SumPO framework.}
\label{fig:methodology_ours}
\vspace{-10pt}
\end{figure*}

Figure~\ref{fig:methodology_ours} illustrates how SumPO performs sentence-level credit assignment for multi-dimensional summarization. For each sampled summary, SumPO first constructs a global reward from structured fact-level judgments of completeness, conciseness, and faithfulness. It then reuses these judgments to compute each sentence's exact Shapley contribution to the global reward. According to these contributions, SumPO redistributes the native GRPO advantage across sentences while preserving its sign and mean across tokens. Table~\ref{tab:core_notation} summarizes the core notation used in SumPO.

\begin{table}[t]
\centering
\savebox{\notationtablebox}{%
\footnotesize
\begin{tabular}{@{}cl@{}}
\toprule
\textbf{Symbol} & \textbf{Description} \\
\midrule
$R_k$
& Global multi-dimensional reward \\

$v_k(S)$
& Reward of sentence coalition \(S\) \\

$\phi_{k,i}$
& Multi-dimensional contribution of sentence \(s_{k,i}\) \\

$\delta_{k,i}$
& Centered and length-corrected contribution \\

$q_{k,i}$
& Verdict-aligned credit allocation \\

$\rho_{k,i}$
& Sentence-level token share \\

$\widehat w_{k,i}$
& Full redistribution multiplier \\

$w_{k,i}$
& Interpolated advantage multiplier \\

$\lambda$
& Redistribution strength \\

$A_{k,t}^{\mathrm{SumPO}}$
& Redistributed token-level advantage \\
\bottomrule
\end{tabular}%
}
\begin{minipage}{\wd\notationtablebox}
\caption{Core notation used in SumPO.}
\label{tab:core_notation}
\centering
\usebox{\notationtablebox}
\end{minipage}
\end{table}

\subsection{Global Multi-Dimensional Reward}
\vspace{5pt}
\label{sec:global_reward}
We use key-fact matching and summary-fact verification to construct fine-grained and interpretable rewards for completeness, conciseness, and faithfulness. Given a source input $x$, let $y_k=(s_{k,1},\ldots,s_{k,N_k})$ denote the $k$-th summary in a sampled group, where $N_k$ is the number of sentences in $y_k$. Let $\mathcal F(x)=\{f_1,\ldots,f_M\}$ be the set of key facts extracted from $x$. A structured matching judge $\mathcal M(\cdot)$ aligns each key fact to either a summary sentence or a null entry. Specifically, $\mathcal M(f_m,s_{k,i})=1$ indicates that sentence $s_{k,i}$ expresses key fact $f_m$, whereas $\mathcal M(f_m,s_{k,i})=0$ indicates that it does not. Completeness and conciseness are then computed as
\newcommand{\rewardeqshift}{\hspace*{-0.01\linewidth}}
\begin{align}
\rewardeqshift
R_k^{\text{comp}}
&=
\frac{1}{M}
\sum_{m=1}^{M}
\mathbb I
\left[
\exists\,s\in y_k,\;
\mathcal M(f_m,s)=1
\right],
\label{eq:completeness_reward}
\\
\rewardeqshift
R_k^{\text{conci}}
&=
\frac{1}{N_k}
\sum_{i=1}^{N_k}
\mathbb I
\left[
\exists\,f\in\mathcal F(x),\;
\mathcal M(f,s_{k,i})=1
\right],
\label{eq:conciseness_reward}
\end{align}
where $\mathbb I[\cdot]$ is the indicator function. Completeness measures the summary's recall of key facts, whereas conciseness measures the density of informative sentences in the summary.

For faithfulness, each summary sentence $s_{k,i}$ is decomposed into a set of atomic facts $\{a_{k,i,1},\ldots,a_{k,i,D_{k,i}}\}$, where $D_{k,i}$ is the number of facts in $s_{k,i}$, and the total number of facts in summary $y_k$ is $D_k=\sum_{i=1}^{N_k}D_{k,i}$. A verification function $\mathcal V(\cdot)$ determines whether each atomic fact is supported by the source input $x$. Faithfulness is then computed as
\begin{equation}
R_k^{\text{faith}}
=
\frac{1}{D_k}
\sum_{i=1}^{N_k}
\sum_{d=1}^{D_{k,i}}
\mathbb I
\left[
\mathcal V(a_{k,i,d},x)=\text{supported}
\right],
\label{eq:faithfulness_reward}
\end{equation}
where faithfulness quantifies the precision of trustworthy summary facts. Implementation details for key-fact extraction, summary-fact decomposition, fact matching, and verification are provided in the experimental setup (Section~\ref{sec:experimental_setup}).

Finally, we aggregate the three dimensions using their arithmetic mean to obtain the global summary reward:
\begin{equation}
R_k
=
\operatorname{Avg}
\left(
R_k^{\text{comp}},
R_k^{\text{conci}},
R_k^{\text{faith}}
\right).
\label{eq:global_reward}
\end{equation}

For the $K$ summaries sampled for the same source input, Equation~\eqref{eq:global_reward} is used in the native GRPO estimator to obtain the trajectory-level advantages $\{A_k^{\mathrm{GRPO}}\}_{k=1}^{K}$.

\subsection{Local Sentence Credit Assignment}
\vspace{3pt}
\label{sec:local_credit}
Inspired by the Shapley value \citep{shapley1953value,NIPS2017_8a20a862} in cooperative game theory, we treat the sentences in summary $y_k$ as players and decompose the global reward $R_k$ into sentence-level contributions. Let $\mathcal N_k=\{1,\ldots,N_k\}$ denote the set of sentence players. For any non-empty coalition $S\subseteq\mathcal N_k$, let $y_k^{S}$ be the ordered subsequence obtained by retaining only the sentences indexed by $S$. We define the coalition value $v_k(S)$ as the reward of $y_k^{S}$ under the reward formulation in Section~\ref{sec:global_reward} and set $v_k(\varnothing)=0$. Since the grand coalition recovers the complete summary, $v_k(\mathcal N_k)=R_k$. Crucially, we reconstruct coalition values by reusing the structured fact-level decisions obtained for the complete summary, without additional evaluator calls. The Shapley contribution of sentence $s_{k,i}$ is defined as
\refstepcounter{equation}%
\label{eq:sentence_shapley}%
\begin{equation*}
\makebox[\linewidth][l]{%
\resizebox{0.92\linewidth}{!}{$\displaystyle
\phi_{k,i}
=
\sum_{S\subseteq\mathcal N_k\setminus\{i\}}
\frac{|S|!\,(N_k-|S|-1)!}{N_k!}
\left[
v_k(S\cup\{i\})-v_k(S)
\right].
$}%
\hfill\text{(\theequation)}%
}
\end{equation*}
Here, $\phi_{k,i}$ is the weighted average of the marginal changes in reward from adding $s_{k,i}$ to each possible predecessor coalition. By the efficiency property of the Shapley value, the sentence contributions sum to the global reward:
\begin{equation}
\sum\nolimits_{i=1}^{N_k}\phi_{k,i}
=
v_k(\mathcal N_k)-v_k(\varnothing)
=
R_k.
\label{eq:shapley_efficiency}
\end{equation}

Equation~\eqref{eq:sentence_shapley} gives the general definition. Under our structured reward construction and arithmetic aggregation, the sentence contributions can be computed exactly without exhaustive coalition enumeration. The detailed derivation and algorithms are provided in Appendix~\ref{app:sumpo}.

The Shapley value $\phi_{k,i}$ measures the contribution of sentence $s_{k,i}$ on the original reward scale, whereas sentence-level redistribution depends on its contribution relative to the other sentences in the same trajectory. We therefore define
\begin{align}
\bar{\phi}_k
&=
\frac{1}{N_k}
\sum\nolimits_{i=1}^{N_k}\phi_{k,i}
=
\frac{R_k}{N_k},
\label{eq:mean_shapley}
\\
\delta_{k,i}
&=
N_k\left(\phi_{k,i}-\bar{\phi}_k\right)
=
N_k\phi_{k,i}-R_k.
\label{eq:length_corrected_shapley}
\end{align}

Centering expresses each sentence's contribution relative to the trajectory mean, while the factor $N_k$ compensates for the dependence of the mean contribution $R_k/N_k$ on the number of sentences. Since $\delta_{k,i}$ is signed and unnormalized, we use a verdict-aligned softmax to obtain a positive, normalized sentence allocation:
\begin{equation}
q_{k,i}
=
\frac{
\exp\!\left(
\operatorname{sign}\!\left(A_k^{\mathrm{GRPO}}\right)
\delta_{k,i}
\right)
}{
\sum\nolimits_{j=1}^{N_k}
\exp\!\left(
\operatorname{sign}\!\left(A_k^{\mathrm{GRPO}}\right)
\delta_{k,j}
\right)
}.
\label{eq:sentence_allocation}
\end{equation}
The resulting allocation satisfies $q_{k,i}>0$ and $\sum_{i=1}^{N_k}q_{k,i}=1$. When $A_k^{\mathrm{GRPO}}>0$, higher-contributing sentences receive more reinforcement. When $A_k^{\mathrm{GRPO}}<0$, lower-contributing sentences receive stronger suppression.

\subsection{Advantage Redistribution and Optimization}
\label{sec:advantage_redistribution}
\vspace{3pt}
The allocations $q_{k,i}$ sum to one across sentences, whereas the GRPO objective averages over tokens within each summary. Using $q_{k,i}$ directly as an advantage multiplier would not generally preserve the mean advantage across tokens. We therefore use token-mass calibration to account for differences in sentence length.

Let the sentences of $y_k$ partition its $T_k$ loss-bearing tokens, with $T_{k,i}$ tokens in sentence $s_{k,i}$. We define the token share of each sentence as
\begin{equation}
\rho_{k,i}
=
\frac{T_{k,i}}{T_k},
\qquad
T_k=\sum_{j=1}^{N_k}T_{k,j}.
\label{eq:sentence_token_share}
\end{equation}
We then compute the mean allocation $C_k$ across tokens and use it to rescale each sentence's allocation:
\begin{equation}
C_k
=
\sum_{j=1}^{N_k}\rho_{k,j}q_{k,j},
\qquad
\widehat w_{k,i}
=
\frac{q_{k,i}}{C_k}.
\label{eq:full_redistribution_weight}
\end{equation}
This common rescaling preserves the ordering and pairwise ratios of the sentence allocations and ensures that $\sum_{i=1}^{N_k}\rho_{k,i}\widehat w_{k,i}=1$.

To control redistribution strength, we interpolate between the unit multiplier of native GRPO and the full-redistribution multiplier:
\begin{equation}
w_{k,i}
=
(1-\lambda)
+
\lambda\widehat w_{k,i},
\qquad
\lambda\in[0,1].
\label{eq:mixed_sentence_weight}
\end{equation}
Setting $\lambda=0$ recovers native GRPO, whereas $\lambda=1$ yields full redistribution. For each loss-bearing token $t$ in sentence $s_{k,i}$, we define the redistributed advantage as
\begin{equation}
A_{k,t}^{\mathrm{SumPO}}
=
w_{k,i}A_k^{\mathrm{GRPO}},
\qquad
t\in s_{k,i}.
\label{eq:sumpo_advantage}
\end{equation}
Since $w_{k,i}>0$, the redistributed advantage of each token has the same sign as $A_k^{\mathrm{GRPO}}$. The interpolated multipliers also satisfy $\sum_{i=1}^{N_k}\rho_{k,i}w_{k,i}=1$ for any $\lambda\in[0,1]$. Thus, redistribution preserves the mean advantage across tokens within each summary:
\begin{equation}
\frac{1}{T_k}
\sum_{t=1}^{T_k}A_{k,t}^{\mathrm{SumPO}}
=
A_k^{\mathrm{GRPO}}
\sum_{i=1}^{N_k}\rho_{k,i}w_{k,i}
=
A_k^{\mathrm{GRPO}}.
\label{eq:mean_advantage_preservation}
\end{equation}

Finally, SumPO replaces the uniform GRPO advantage in the PPO-style clipped surrogate with the redistributed token-level advantages, leaving the KL regularization term unchanged:
\refstepcounter{equation}%
\label{eq:sumpo_loss}%
\begin{equation*}
\makebox[\linewidth][l]{%
\resizebox{0.92\linewidth}{!}{$\displaystyle
\mathcal L_{\mathrm{SumPO}}(\theta)
=
-\frac{1}{K}
\sum_{k=1}^{K}
\frac{1}{T_k}
\sum_{i=1}^{N_k}
\sum_{t\in s_{k,i}}
\left[
\mathcal J_{k,t}
\left(
A_{k,t}^{\mathrm{SumPO}}
\right)
-
\beta D_{\mathrm{KL},k,t}
\right].
$}%
\hfill\text{(\theequation)}%
}
\end{equation*}

\vspace{-10pt}
\section{Experiments}
\label{sec:experiments}

\subsection{Experimental Setup}
\label{sec:experimental_setup}
\vspace{5pt}
\noindent\textbf{Datasets and Preprocessing.}\quad We evaluate SumPO on four well-established text summarization datasets spanning diverse input structures, domains, and lengths. For document summarization, we use CNNDM \citep{nallapati-etal-2016-abstractive}, a news summarization dataset, and GovReport \citep{huang-etal-2021-efficient}, a benchmark for summarizing lengthy government reports. For conversation summarization, we use SAMSum \citep{gliwa-etal-2019-samsum}, which consists of everyday messenger-style dialogues, and MeetingBank \citep{hu-etal-2023-meetingbank}, which contains transcripts of long city council meetings.

For each dataset, we first remove near-duplicate examples using a Jaccard similarity threshold of $0.60$. We then remove source-length outliers using Tukey's fences with an interquartile range multiplier of $1.5$ and retain only examples containing 64--8,192 source tokens\footnote{We use the \texttt{o200k\_base} encoding of GPT-4o, implemented in \texttt{tiktoken}, for dataset preprocessing and token statistics.}. From the remaining data, we randomly sample 1,200 training examples \citep{zhong-etal-2021-qmsum} for policy optimization and 300 test examples \citep{zhou2026largescalemultidimensionalempiricalstudy} for evaluation. Table~\ref{tab:dataset_statistics} reports the detailed statistics.

\vspace{5pt}
\noindent\textbf{Baselines and Comparison Methods.}\quad We conduct experiments with the post-trained Qwen3.5-4B\footnote{\url{https://huggingface.co/Qwen/Qwen3.5-4B}} and Qwen3.5-9B\footnote{\url{https://huggingface.co/Qwen/Qwen3.5-9B}} checkpoints. \emph{Baseline} denotes the corresponding checkpoint without summarization-specific parameter updates. \emph{DPO (best--worst)} applies Direct Preference Optimization \citep{NEURIPS2023_a85b405e} to preference pairs constructed from candidate summaries generated by the initial policy. We rank the candidates by their global rewards and select the highest- and lowest-reward summaries as the chosen and rejected responses, respectively. The initial checkpoint serves as the frozen reference policy. \emph{GRPO (global)} is our principal online reinforcement-learning baseline. It normalizes global rewards within each prompt-specific response group and assigns the resulting trajectory-level advantage uniformly to all loss-bearing summary tokens.

\begin{figure}[pos=t,abovecap=0pt]
\centering
\includegraphics[width=0.99999\linewidth]{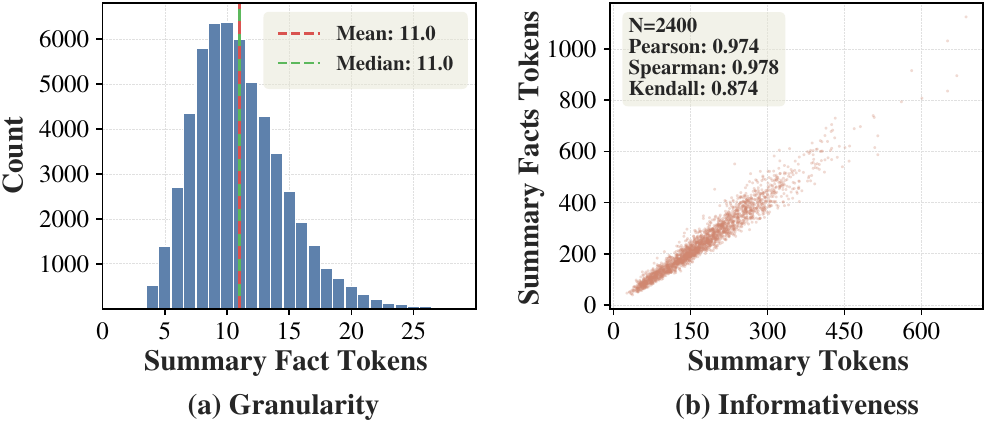}
\caption{Statistics of decomposed summary facts. We analyze 2,400 summaries generated by Qwen3.5-4B and Qwen3.5-9B across the test sets of four datasets. (a) The concise facts demonstrate fine decomposition granularity. (b) The strong correlation between summary length and total fact length indicates that our decomposition consistently preserves information across summaries of different lengths.}
\label{fig:summary_fact_statistics}
\vspace{-3pt}
\end{figure}

\vspace{5pt}
\noindent\textbf{Reward and Evaluation Protocol.}\quad Training rewards and evaluation metrics follow the structured multi-dimensional formulation in Eqs.~\eqref{eq:completeness_reward}--\eqref{eq:global_reward}. For each source input, we use \texttt{DeepSeek-V4-Pro-high}\footnote{\texttt{high} denotes the reasoning-effort level, and we access the model via the \href{https://deepinfra.com}{DeepInfra} API.} to extract key facts. The extraction instruction requires each key fact to be salient and atomic. Table~\ref{tab:dataset_statistics} reports dataset-level statistics of the extracted key facts. For each generated summary, we use \texttt{DeepSeek-V4-Flash-Instruct} to obtain sentence-aligned atomic facts. The decomposition is required to be lossless and atomic. Figure~\ref{fig:summary_fact_statistics} validates the fine granularity and information coverage of the resulting atomic facts. We then use \texttt{DeepSeek-V4-Flash-high} for key-fact matching and summary-fact verification. All model calls in the reward and evaluation pipeline use a temperature of $0$.

For held-out evaluation, we compute completeness, conciseness, and faithfulness for every generated summary and report the dataset-level macro average of each dimension. In the meta-evaluation (Section~\ref{sec:meta_evaluation}), we conduct a human quality assessment of the key facts and examine the stability of fact matching and verification, as well as their agreement with human judgments.

\begin{table*}
\caption{Statistics of the processed datasets used in our experiments. Source-token, source-sentence, and extracted key-fact counts are reported as mean (minimum--maximum) over the pooled 1,200 training and 300 test examples in each dataset. On average, long inputs contain more extracted key facts than short inputs within each input type, whereas dialogue datasets contain fewer than document datasets, consistent with their looser information structure and lower density of salient content \citep{ZHANGHUI2026101958}.}
\label{tab:dataset_statistics}
\centering
\setlength{\tabcolsep}{6pt}
\renewcommand{\arraystretch}{1.15}
\resizebox{0.99999\textwidth}{!}{%
\begin{tabular}{@{}lcccccccc@{}}
\toprule
\textbf{Dataset} & \textbf{Type} & \textbf{Domain} & \textbf{Length} & \textbf{Train} & \textbf{Test} & \textbf{Tokens (Min--Max)} & \textbf{Sents. (Min--Max)} & \textbf{Key Facts (Min--Max)} \\
\midrule
CNNDM \citep{nallapati-etal-2016-abstractive} & Document & News & Short & 1,200 & 300 & 713.9 (129--1,829) & 27.5 (4--64) & 12.2 (3--28) \\
GovReport \citep{huang-etal-2021-efficient} & Document & Report & Long & 1,200 & 300 & 5,129.6 (517--8,191) & 161.6 (15--330) & 20.2 (7--48) \\
SAMSum \citep{gliwa-etal-2019-samsum} & Dialogue & Daily & Short & 1,200 & 300 & 165.8 (64--565) & 13.1 (4--30) & 7.1 (2--18) \\
MeetingBank \citep{hu-etal-2023-meetingbank} & Dialogue & Meeting & Long & 1,200 & 300 & 2,303.1 (512--8,098) & 154.3 (25--468) & 9.4 (3--20) \\
\bottomrule
\end{tabular}%
}
\end{table*}

\vspace{5pt}
\noindent\textbf{Training and Implementation Details.}\quad Each 1,200 example training split is traversed once for online policy optimization. GRPO and SumPO use the same training configuration to ensure a controlled comparison. Each outer batch contains 24 source prompts, with four rollouts sampled per prompt, yielding 96 trajectories. Following the standard GRPO formulation, policy updates use the PPO-style clipped objective. The 96 trajectories are divided into two policy-update minibatches of 48 trajectories, with a per-GPU microbatch size of 1 for actor, reference-policy, and old-policy log-probability computations. We perform one policy-update epoch per outer batch, resulting in 50 outer steps and 100 optimization steps for each training run. We use AdamW \citep{loshchilov2019decoupledweightdecayregularization} with a learning rate of $1\times10^{-6}$, a constant learning-rate schedule without warmup, weight decay of $0.01$, Adam coefficients $(0.9,0.999)$, and a maximum gradient norm of $1.0$. The PPO clipping coefficient is $0.2$, the KL regularization coefficient is $10^{-3}$, and no entropy bonus is applied. Rollouts are sampled with temperature $1.0$. For SumPO, we evaluate redistribution strengths $\lambda\in\{0.5,1.0\}$.

For DPO, we sample four candidates per training example from the initial policy with temperature $1.0$. We retain the best--worst preference pair only when the reward margin between the two candidates is at least $0.01$. DPO is trained for one epoch with a global pair batch size of 12 and a per-GPU microbatch size of 1. We use AdamW with a learning rate of $5\times10^{-7}$, weight decay of $0.01$, and $\beta_{\mathrm{DPO}}=0.1$.

Training is implemented with VERL 0.9.0.dev0\footnote{\url{https://github.com/verl-project/verl}}, vLLM 0.19.1\footnote{\url{https://github.com/vllm-project/vllm}}, PyTorch 2.10.0\footnote{\url{https://github.com/pytorch/pytorch}}, Transformers 5.12.1\footnote{\url{https://github.com/huggingface/transformers}}, and Ray 2.55.1\footnote{\url{https://github.com/ray-project/ray}}. Each run uses three NVIDIA A100-SXM4-80GB GPUs with bfloat16 computation, FSDP, gradient checkpointing, and CPU offloading. For held-out evaluation, we generate one summary for each of the 300 test examples in every dataset using temperature $0$.

Across four training configurations (DPO, GRPO, and SumPO with $\lambda\in\{0.5,1.0\}$), two model scales, and four datasets, we generate 153,600 candidate summaries for training. Each summary requires three API calls for key-fact matching, summary-fact decomposition, and summary-fact verification, resulting in approximately 460,800 API calls during training. Evaluating five model variants across the eight model--dataset settings requires approximately 36,000 additional API calls. In total, the main experiments involve nearly 0.5 million summary-level API calls, excluding source-side key-fact extraction. The complete experimental campaign incurs approximately \$1,130 in API costs and requires about 24 days of cumulative training time.

\begin{table*}[width=0.99999\textwidth,cols=17,pos=t]
\caption{Main evaluation results on four summarization datasets. Comp., Conci., and Faith. denote completeness, conciseness, and faithfulness, respectively. Avg. indicates overall multi-dimensional performance. All scores are macro-averaged (\%). Bold and underlined values represent the highest score for each metric within each model--dataset setting.}
\label{tab:main_results}
\scriptsize
\setlength{\tabcolsep}{0.5pt}
\renewcommand{\arraystretch}{1.3}
\begin{tabular*}{\tblwidth}{
@{} L!{\hspace{4pt}\vrule width \arrayrulewidth\hspace{-4.75pt}}
CCCC!{\hspace{4pt}\vrule width \arrayrulewidth\hspace{-4.75pt}}
CCCC!{\hspace{4pt}\vrule width \arrayrulewidth\hspace{-4.75pt}}
CCCC!{\hspace{4pt}\vrule width \arrayrulewidth\hspace{-4.75pt}}
CCCC
@{}}
\toprule
\multicolumn{1}{L}{} & \multicolumn{8}{C}{\textbf{Document Input}}
& \multicolumn{8}{C}{\textbf{Dialogue Input}} \\
\cmidrule(lr){2-9}
\cmidrule(lr){10-17}
\multicolumn{1}{L}{\textbf{Method}}
& \multicolumn{4}{C}{\textbf{CNNDM}}
& \multicolumn{4}{C}{\textbf{GovReport}}
& \multicolumn{4}{C}{\textbf{SAMSum}}
& \multicolumn{4}{C}{\textbf{MeetingBank}} \\
\cmidrule(lr){2-5}
\cmidrule(lr){6-9}
\cmidrule(lr){10-13}
\cmidrule(lr){14-17}
\multicolumn{1}{L}{} & Comp. & Conci. & Faith. & \multicolumn{1}{C}{\textbf{Avg.}}
& Comp. & Conci. & Faith. & \multicolumn{1}{C}{\textbf{Avg.}}
& Comp. & Conci. & Faith. & \multicolumn{1}{C}{\textbf{Avg.}}
& Comp. & Conci. & Faith. & \textbf{Avg.} \\
\midrule
\multicolumn{17}{@{}>{\columncolor{modelgray}}l@{}}{\textbf{Qwen3.5-4B}} \\
\qwenicon\hspace{0.30em}Baseline
& 41.75 & 53.01 & 92.79 & 62.51
& 24.46 & 36.74 & 93.66 & 51.62
& 65.57 & 58.68 & 89.57 & 71.27
& 30.08 & 29.49 & 90.41 & 49.99 \\
\textit{w.} DPO (best--worst)
& 50.51 & 59.40 & 93.06 & 67.66
& 33.52 & 45.63 & 93.76 & 57.64
& 77.13 & 69.11 & 91.07 & 79.10
& 41.40 & 43.16 & 91.19 & 58.58 \\
\textit{w.} GRPO (global)
& 84.32 & 71.69 & \textbf{\underline{97.79}} & 84.60
& 45.24 & 59.53 & 93.98 & 66.25
& 89.57 & 76.19 & 95.67 & 87.14
& 56.23 & 53.99 & 92.98 & 67.74 \\
\textbf{\textit{w.} SumPO} ($\lambda=0.5$)
& \textbf{\underline{84.84}} & 73.32 & 97.50 & \textbf{\underline{85.22}}
& 47.38 & 60.52 & 94.16 & 67.36
& \textbf{\underline{91.46}} & 81.49 & 95.55 & 89.50
& \textbf{\underline{61.80}} & 53.92 & \textbf{\underline{93.02}} & \textbf{\underline{69.58}} \\
\textbf{\textit{w.} SumPO} ($\lambda=1.0$)
& 79.34 & \textbf{\underline{78.17}} & 97.11 & 84.88
& \textbf{\underline{50.03}} & \textbf{\underline{63.03}} & \textbf{\underline{94.21}} & \textbf{\underline{69.09}}
& 88.94 & \textbf{\underline{87.05}} & \textbf{\underline{95.72}} & \textbf{\underline{90.57}}
& 61.22 & \textbf{\underline{54.22}} & 92.16 & 69.20 \\
\midrule
\multicolumn{17}{@{}>{\columncolor{modelgray}}l@{}}{\textbf{Qwen3.5-9B}} \\
\qwenicon\hspace{0.30em}Baseline
& 47.40 & 59.60 & 93.67 & 66.89
& 27.97 & 40.36 & 94.87 & 54.40
& 70.60 & 65.15 & 91.87 & 75.87
& 37.22 & 34.43 & 91.15 & 54.27 \\
\textit{w.} DPO (best--worst)
& 57.73 & 68.38 & 94.11 & 73.41
& 35.23 & 47.79 & 95.59 & 59.54
& 83.11 & 77.91 & 93.37 & 84.80
& 45.67 & 44.86 & 91.80 & 60.77 \\
\textit{w.} GRPO (global)
& 84.78 & 73.13 & 97.06 & 84.99
& 55.18 & 49.37 & 96.46 & 67.00
& 89.65 & 87.48 & 95.29 & 90.81
& 66.18 & 47.51 & 92.83 & 68.84 \\
\textbf{\textit{w.} SumPO} ($\lambda=0.5$)
& \textbf{\underline{85.60}} & 73.85 & \textbf{\underline{98.50}} & 85.98
& 57.41 & 54.78 & \textbf{\underline{96.58}} & 69.59
& \textbf{\underline{91.23}} & 90.32 & 96.35 & 92.63
& \textbf{\underline{70.85}} & 51.23 & 92.81 & 71.63 \\
\textbf{\textit{w.} SumPO} ($\lambda=1.0$)
& 80.79 & \textbf{\underline{79.83}} & 97.61 & \textbf{\underline{86.08}}
& \textbf{\underline{58.37}} & \textbf{\underline{60.69}} & 96.51 & \textbf{\underline{71.86}}
& 89.02 & \textbf{\underline{92.47}} & \textbf{\underline{96.75}} & \textbf{\underline{92.75}}
& 65.40 & \textbf{\underline{57.22}} & \textbf{\underline{93.70}} & \textbf{\underline{72.11}} \\
\bottomrule
\end{tabular*}
\vspace{-5pt}
\end{table*}

\begin{figure*}[t]
\centering
\includegraphics[width=0.99999\textwidth]{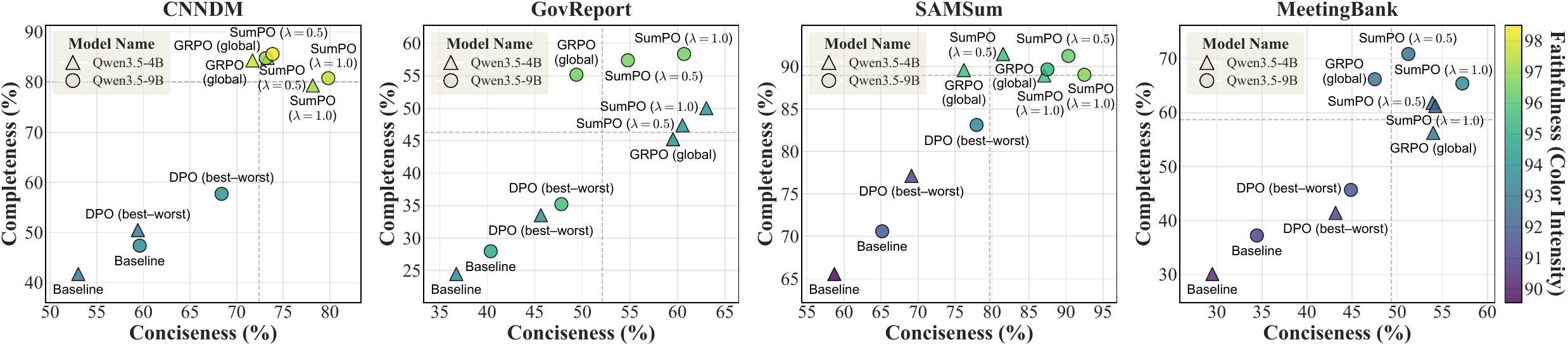}
\vspace{-10pt}
\caption{Multi-dimensional performance of the ten model--method configurations on each dataset, corresponding to Table~\ref{tab:main_results}. Dashed lines indicate the median conciseness and completeness across the ten configurations. All scores are percentages, and axis ranges are dataset-specific. SumPO consistently appears on the Pareto frontier.}
\label{fig:main_evaluation_scatter}
\vspace{-6pt}
\end{figure*}

\vspace{3pt}
\subsection{Main Results}
\vspace{5pt}
\noindent Table~\ref{tab:main_results} and Figure~\ref{fig:main_evaluation_scatter} present the main evaluation results across two model scales and four datasets. We examine SumPO's overall multi-dimensional performance and the impact of redistribution strength.

\vspace{5pt}
\noindent\textbf{Overall Multi-Dimensional Performance.}\quad SumPO consistently outperforms GRPO in overall multi-dimensional performance. Both partial ($\lambda=0.5$) and full ($\lambda=1.0$) redistribution achieve higher \textit{Avg.} scores than GRPO in all eight model--dataset settings, yielding gains in all 16 matched comparisons. GRPO also consistently outperforms DPO, which in turn outperforms the baseline across all three dimensions. Averaged across the eight settings, the overall scores are 60.85 for the baseline, 67.69 for DPO, and 77.17 for GRPO. SumPO further raises the score to 78.94 with $\lambda=0.5$ and 79.57 with $\lambda=1.0$, yielding absolute gains of 1.77 and 2.40 points over GRPO, respectively. These results demonstrate the benefits of sentence-level credit assignment under the same global reward function.

The magnitude of these gains varies across model scales and datasets. Averaged across the four datasets, partial redistribution improves on GRPO by 1.48 points for Qwen3.5-4B and 2.05 points for Qwen3.5-9B. The corresponding gains under full redistribution are 2.00 and 2.79 points. At both redistribution strengths, Qwen3.5-9B exhibits larger gains on CNNDM, GovReport, and MeetingBank, with SAMSum being the only exception. Averaged across both model scales and redistribution strengths, the gains are largest on GovReport (2.85 points), followed by SAMSum (2.39), MeetingBank (2.34), and CNNDM (0.75).

\noindent\textbf{Impact of Redistribution Strength.}\quad As illustrated in Figure~\ref{fig:main_evaluation_scatter}, only SumPO configurations lie on the Pareto frontier for each dataset. However, the two redistribution strengths achieve their overall gains through different patterns of improvement.

Partial redistribution yields comparatively balanced improvements in completeness and conciseness. Relative to GRPO, it improves completeness in all eight settings and conciseness in seven, with mean gains of 2.43 and 2.57 points, respectively. Full redistribution achieves the highest conciseness in all eight settings, improving on GRPO by 6.72 points on average. In contrast, completeness improves in only three settings, with a mean gain of 0.25 points across all eight. Faithfulness remains comparatively stable, with modest mean gains of 0.30 and 0.21 points under partial and full redistribution, respectively.

Increasing $\lambda$ from 0.5 to 1.0 further improves conciseness in all eight settings but reduces completeness in six. At both model scales, this trade-off holds on CNNDM, SAMSum, and MeetingBank. Full redistribution achieves a higher \textit{Avg.} than partial redistribution in all four Qwen3.5-9B settings and two Qwen3.5-4B settings. The two exceptions are CNNDM and MeetingBank with Qwen3.5-4B. Thus, the higher mean overall score under full redistribution stems primarily from stronger conciseness gains. These findings highlight the role of $\lambda$ in controlling the completeness--conciseness trade-off.

\begin{table*}[width=0.99999\textwidth,cols=13,pos=t]
\caption{Sentence-level key-fact matching and faithfulness statistics for GRPO and SumPO. Matched key facts per sentence (KFs/Sent.) and unmatched sentences per summary (US/Summ.) are reported as average counts, whereas sentence-level faithfulness (Sent. Faith.) is reported as a percentage ($\%$). Higher values (\textcolor{green}{$\uparrow$}) indicate better performance for KFs/Sent. and Sent. Faith., whereas lower values (\textcolor{green}{$\downarrow$}) indicate better performance for US/Summ.}
\label{tab:sentence_level_statistics}
\scriptsize
\setlength{\tabcolsep}{0.5pt}
\renewcommand{\arraystretch}{1}
\begin{tabular*}{\tblwidth}{
@{} L!{\hspace{9pt}\vrule width \arrayrulewidth\hspace{-4pt}}
CCC!{\hspace{10pt}\vrule width \arrayrulewidth\hspace{-4pt}}
CCC!{\hspace{10pt}\vrule width \arrayrulewidth\hspace{-4pt}}
CCC!{\hspace{10pt}\vrule width \arrayrulewidth\hspace{-4pt}}
CCC
@{}}
\toprule
\multicolumn{1}{L}{\multirow[c]{2}{*}[-6pt]{\textbf{Method}}}
& \multicolumn{3}{C}{\textbf{CNNDM}}
& \multicolumn{3}{C}{\textbf{GovReport}}
& \multicolumn{3}{C}{\textbf{SAMSum}}
& \multicolumn{3}{C}{\textbf{MeetingBank}} \\
\cmidrule(lr){2-4}
\cmidrule(lr){5-7}
\cmidrule(lr){8-10}
\cmidrule(lr){11-13}
\multicolumn{1}{L}{} & \makecell[c]{KFs/\\ Sent.} & \makecell[c]{US/\\ Summ.} & \multicolumn{1}{C}{\makecell[c]{Sent.\\ Faith.}}
& \makecell[c]{KFs/\\ Sent.} & \makecell[c]{US/\\ Summ.} & \multicolumn{1}{C}{\makecell[c]{Sent.\\ Faith.}}
& \makecell[c]{KFs/\\ Sent.} & \makecell[c]{US/\\ Summ.} & \multicolumn{1}{C}{\makecell[c]{Sent.\\ Faith.}}
& \makecell[c]{KFs/\\ Sent.} & \makecell[c]{US/\\ Summ.} & \multicolumn{1}{C}{\makecell[c]{Sent.\\ Faith.}} \\
\midrule
\multicolumn{13}{@{}>{\columncolor{modelgray}}l@{}}{\textbf{Qwen3.5-4B}} \\
\textit{w.} GRPO (global)
& 1.04 & 2.87 & 97.74
& 0.78 & 4.48 & 94.07
& 1.24 & 1.31 & 95.57
& 0.70 & 3.45 & 93.00 \\
\textit{w.} SumPO ($\lambda=0.5$)
& 1.09 & 2.65 & 97.66
& 0.78 & 4.63 & 94.55
& 1.47 & 0.88 & 95.59
& 0.70 & 3.88 & 92.99 \\
\textit{w.} SumPO ($\lambda=1.0$)
& 1.18 & 1.77 & 97.29
& 0.84 & 4.33 & 94.55
& 1.72 & 0.57 & 96.03
& 0.73 & 3.62 & 92.40 \\
\midrule
\multicolumn{13}{@{}>{\columncolor{modelgray}}l@{}}{\textbf{Qwen3.5-9B}} \\
\textit{w.} GRPO (global)
& 1.11 & 2.59 & 97.22
& 0.57 & 9.50 & 96.75
& 1.87 & 0.48 & 95.41
& 0.58 & 5.62 & 92.69 \\
\textit{w.} SumPO ($\lambda=0.5$)
& 1.09 & 2.68 & 98.56
& 0.63 & 8.08 & 96.76
& 2.06 & 0.32 & 96.43
& 0.63 & 5.24 & 92.98 \\
\textit{w.} SumPO ($\lambda=1.0$)
& 1.30 & 1.61 & 97.79
& 0.72 & 6.26 & 96.74
& 2.26 & 0.23 & 96.68
& 0.76 & 3.45 & 93.60 \\
\bottomrule
\end{tabular*}
\vspace{-9pt}
\end{table*}

\begin{table*}[width=0.99999\textwidth,cols=13,pos=t]
\caption{Summary statistics for GRPO and SumPO. Tokens per summary (Tok./Summ.) and sentences per summary (Sent./Summ.) are averaged over the test outputs, whereas tokens per sentence (Tok./Sent.) is averaged over all generated summary sentences.}
\label{tab:output_structure_statistics}
\scriptsize
\setlength{\tabcolsep}{0.5pt}
\renewcommand{\arraystretch}{1}
\begin{tabular*}{\tblwidth}{
@{} L!{\hspace{9pt}\vrule width \arrayrulewidth\hspace{-4pt}}
CCC!{\hspace{10pt}\vrule width \arrayrulewidth\hspace{-4pt}}
CCC!{\hspace{10pt}\vrule width \arrayrulewidth\hspace{-4pt}}
CCC!{\hspace{10pt}\vrule width \arrayrulewidth\hspace{-4pt}}
CCC
@{}}
\toprule
\multicolumn{1}{L}{\multirow[c]{2}{*}[-6pt]{\textbf{Method}}}
& \multicolumn{3}{C}{\textbf{CNNDM}}
& \multicolumn{3}{C}{\textbf{GovReport}}
& \multicolumn{3}{C}{\textbf{SAMSum}}
& \multicolumn{3}{C}{\textbf{MeetingBank}} \\
\cmidrule(lr){2-4}
\cmidrule(lr){5-7}
\cmidrule(lr){8-10}
\cmidrule(lr){11-13}
\multicolumn{1}{L}{} & \makecell[c]{Tok./\\ Summ.} & \makecell[c]{Sent./\\ Summ.} & \multicolumn{1}{C}{\makecell[c]{Tok./\\ Sent.}}
& \makecell[c]{Tok./\\ Summ.} & \makecell[c]{Sent./\\ Summ.} & \multicolumn{1}{C}{\makecell[c]{Tok./\\ Sent.}}
& \makecell[c]{Tok./\\ Summ.} & \makecell[c]{Sent./\\ Summ.} & \multicolumn{1}{C}{\makecell[c]{Tok./\\ Sent.}}
& \makecell[c]{Tok./\\ Summ.} & \makecell[c]{Sent./\\ Summ.} & \makecell[c]{Tok./\\ Sent.} \\
\midrule
\multicolumn{13}{@{}>{\columncolor{modelgray}}l@{}}{\textbf{Qwen3.5-4B}} \\
\textit{w.} GRPO (global)
& 358.57 & 9.44 & 37.98
& 410.28 & 10.84 & 37.85
& 132.74 & 5.21 & 25.48
& 225.71 & 7.26 & 31.08 \\
\textit{w.} SumPO ($\lambda=0.5$)
& 340.06 & 9.16 & 37.14
& 416.22 & 11.42 & 36.44
& 126.61 & 4.47 & 28.35
& 301.12 & 8.17 & 36.87 \\
\textit{w.} SumPO ($\lambda=1.0$)
& 274.05 & 7.78 & 35.24
& 443.75 & 11.24 & 39.47
& 124.66 & 3.76 & 33.18
& 284.94 & 7.69 & 37.07 \\
\midrule
\multicolumn{13}{@{}>{\columncolor{modelgray}}l@{}}{\textbf{Qwen3.5-9B}} \\
\textit{w.} GRPO (global)
& 324.89 & 8.96 & 36.26
& 666.77 & 18.25 & 36.54
& 123.69 & 3.45 & 35.85
& 342.01 & 10.35 & 33.03 \\
\textit{w.} SumPO ($\lambda=0.5$)
& 349.10 & 9.20 & 37.93
& 585.31 & 17.23 & 33.97
& 113.91 & 3.19 & 35.74
& 348.90 & 10.32 & 33.80 \\
\textit{w.} SumPO ($\lambda=1.0$)
& 276.80 & 7.24 & 38.21
& 535.03 & 15.28 & 35.01
& 109.61 & 2.84 & 38.55
& 303.44 & 7.83 & 38.75 \\
\bottomrule
\end{tabular*}
\end{table*}

\vspace{3pt}
\subsection{Further Analysis}
\vspace{5pt}
\noindent To understand the completeness--conciseness trade-off observed in Table~\ref{tab:main_results}, we examine how redistribution strength affects the concentration of key facts and the structure of generated summaries.

\vspace{5pt}
\noindent\textbf{Information Concentration.}\quad As shown in Table~\ref{tab:sentence_level_statistics}, partial redistribution has mixed effects on key-fact matching relative to GRPO. In contrast, full redistribution increases the average number of matched key facts per sentence in all eight settings and reduces the number of unmatched sentences per summary in seven. Increasing $\lambda$ from 0.5 to 1.0 yields both changes in all eight settings. These results indicate that stronger redistribution consistently increases the concentration of key information within summary sentences.

Sentence-level faithfulness remains comparatively stable. Averaged across the eight settings, it reaches 95.31\% for GRPO, 95.69\% for partial redistribution, and 95.64\% for full redistribution. Both SumPO configurations achieve modest average gains over GRPO. The primary effect of stronger redistribution therefore lies in greater key-fact concentration.

\vspace{5pt}
\noindent\textbf{Summary Structure.}\quad As shown in Table~\ref{tab:output_structure_statistics}, partial redistribution produces no consistent change in summary or sentence length relative to GRPO. Nevertheless, the average number of matched key facts per summary increases in all eight settings, including the five with fewer sentences. Increasing $\lambda$ from 0.5 to 1.0 produces a more consistent structural shift. The average number of sentences per summary decreases in all eight settings, while the average number of tokens per sentence increases in seven. Stronger redistribution thus concentrates key information in fewer, generally longer sentences.

This structural shift helps explain the multi-dimensional trade-off observed in Table~\ref{tab:main_results}. In all eight settings, the number of unmatched sentences decreases proportionally more than the total sentence count, consistent with the gains in conciseness. However, greater information concentration does not necessarily translate into broader key-fact coverage. In precisely the six settings where completeness declines, the increase in matched key facts per sentence is insufficient to offset the reduction in sentence count.

\subsection{Meta Evaluation}
\label{sec:meta_evaluation}

\vspace{5pt}
\noindent\textbf{Importance of Extracted Key Facts.}\quad We conduct a human assessment to determine whether the key facts extracted by \texttt{DeepSeek-V4-Pro-high} capture essential information from their source inputs. We randomly sample 40 test inputs from each dataset, yielding 160 inputs and 1,896 extracted key facts. Four NLP graduate students are divided into two annotation groups, and both members of each group independently label every fact assigned to that group as key or non-key. To reduce cognitive load, we follow prior work \citep{zhou2026largescalemultidimensionalempiricalstudy} and apply context mapping, which highlights up to 25\scalebox{0.90}{$\%$} of the source sentences most semantically similar to each fact\footnote{We use \texttt{text-embedding-3-small} from OpenAI to obtain sentence and fact embeddings.}. As shown in Table~\ref{tab:key_fact_importance}, both annotators label 90.2\scalebox{0.90}{$\%$} of the extracted facts as key, with dataset-level ratios ranging from 88.4\scalebox{0.90}{$\%$} to 93.3\scalebox{0.90}{$\%$}. The overall inter-annotator agreement reaches a Cohen's $\kappa$ of 0.61. These results indicate that the extracted key facts predominantly capture information that humans consider essential across all four datasets.

\vspace{5pt}
\noindent\textbf{Stability of Fact Matching and Verification.}\quad To assess the stability of LLM-based fact checking, we consider six model-method configurations formed by pairing Qwen3.5-4B and Qwen3.5-9B with GRPO, SumPO ($\lambda=0.5$), and SumPO ($\lambda=1.0$). We randomly sample 200 summaries from each configuration, with 50 from each dataset, yielding 1,200 summaries in total. We then perform three independent runs of key-fact matching and summary-fact verification using \texttt{DeepSeek-V4-Flash-high}. As shown in Table~\ref{tab:evaluation_stability}, Krippendorff's $\alpha$ ranges from 0.908 to 0.975 across the three dimensions, indicating excellent agreement in summary-level scores across repeated evaluations.

\begin{table}[t]
\caption{Human assessment of key-fact importance. Important Ratio is the proportion both annotators label as key, and Cohen's $\kappa$ measures agreement on key/non-key labels.}
\label{tab:key_fact_importance}
\centering
\footnotesize
\setlength{\tabcolsep}{6pt}
\renewcommand{\arraystretch}{1.0}
\begin{tabular}{@{}lccc@{}}
\toprule
\textbf{Dataset} & \textbf{Key Facts} & \textbf{Important Ratio} & \textbf{Cohen's $\kappa$} \\
\midrule
CNNDM      & 473 & 0.896 & 0.633 \\
GovReport   & 753 & 0.884 & 0.596 \\
SAMSum      & 284 & 0.915 & 0.647 \\
MeetingBank & 386 & 0.933 & 0.575 \\
\midrule
\textbf{Total} & \textbf{1,896} & \textbf{0.902} & \textbf{0.610} \\
\bottomrule
\end{tabular}
\vspace{-5pt}
\end{table}

\begin{table}[t]
\caption{Evaluation stability across three runs. We report Krippendorff's $\alpha$ to quantify agreement in summary-level scores.}
\label{tab:evaluation_stability}
\centering
\footnotesize
\setlength{\tabcolsep}{6pt}
\renewcommand{\arraystretch}{1.0}
\begin{tabular}{@{}lcc@{}}
\toprule
\textbf{Dimension} & \textbf{Dual Fact-Checking} & \textbf{Krippendorff's $\alpha$} \\
\midrule
Completeness & Key-Fact Matching         & 0.966 \\
Conciseness  & Key-Fact Matching         & 0.975 \\
Faithfulness & Summary-Fact Verification & 0.908 \\
\bottomrule
\end{tabular}
\end{table}

\vspace{5pt}
\noindent\textbf{Alignment with Human Judgments.}\quad To assess alignment with human judgments, we draw a stratified random sample of 120 summaries from the 1,200-summary stability set. We randomly select five summaries from each of the 24 model-method-dataset settings. The resulting set contains 1,372 key facts and 3,820 atomic summary facts. Six graduate students are divided into two groups of three. Members of one group independently perform key-fact matching, while members of the other perform summary-fact verification. Annotators are blinded to system identities, and no LLM pre-annotations are provided during the standard annotation process. To reduce cognitive load, an embedding-based context-mapping interface highlights up to three candidate summary sentences for matching and the top 25\scalebox{0.90}{$\%$} of source sentences for verification. For difficult cases, annotators refer to judgments from at least three LLMs\footnote{We require annotators to access the designated platform at \url{https://openrouter.ai/chat}.} before making their own decisions. Gold labels are determined by majority vote. When the three initial matching assignments differ, the case is re-examined until at least two annotators agree. Across the final decisions, Fleiss' $\kappa$ is 0.84 for key-fact matching, computed over flattened binary fact-sentence mapping matrices, and 0.65 for summary-fact verification.

We evaluate five LLM fact-checkers against these gold annotations, using macro-F1 for key-fact matching and balanced accuracy (BAcc) for summary-fact verification. As shown in Table~\ref{tab:human_judgment_alignment}, \texttt{DeepSeek-V4-Flash-high} achieves the strongest alignment on both tasks, supporting its use in our evaluation pipeline.

\vspace{5pt}
\noindent\textbf{Quality of Human-Written Reference Summaries.}\quad We re-evaluate the original human-written reference summaries for all 1,200 test inputs using the same fact-checking pipeline. As presented in Table~\ref{tab:human_reference_quality}, human references underperform both baseline models in all three individual dimensions and in overall multi-dimensional performance. This result shows that human references should not automatically be treated as upper bounds for summary quality. Their imperfections may introduce reference-specific bias into similarity-based evaluation: metrics such as ROUGE \citep{lin-2004-rouge,zhou-etal-2023-multi} and BERTScore \citep{zhang2020bertscoreevaluatingtextgeneration} may penalize higher-quality summaries that diverge from incomplete references while rewarding outputs that reproduce their omissions or other defects. Reference similarity alone should therefore not be treated as a reliable proxy for summary quality.

\begin{table}[t]
\caption{Alignment of LLM-based fact checking with human judgments.}
\label{tab:human_judgment_alignment}
\centering
\footnotesize
\setlength{\tabcolsep}{6pt}
\renewcommand{\arraystretch}{1.0}
\begin{tabular}{@{}lcc@{}}
\toprule
\multirow{2}{*}[-2.5pt]{\textbf{LLM as a Fact-Checker}}
& \textbf{Matching}
& \textbf{Verification} \\
\cmidrule(lr){2-2}
\cmidrule(lr){3-3}
& Macro-F1
& BAcc \\
\midrule
GPT-4o (\textit{Previous SOTA Judge}) & 0.925 & 0.782 \\
\midrule
Qwen3.5-397B-A17B-Thinking & 0.932 & 0.823 \\
GLM-5-Thinking & 0.939 & 0.851 \\
Kimi-K2.5-Thinking & 0.944 & 0.812 \\
DeepSeek-V4-Flash-High & \textbf{0.948} & \textbf{0.863} \\
\bottomrule
\end{tabular}
\vspace{-5pt}
\end{table}

\begin{table}[t]
\caption{Multi-dimensional performance of human-written reference summaries. They substantially underperform both baselines.}
\label{tab:human_reference_quality}
\centering
\footnotesize
\setlength{\tabcolsep}{8pt}
\renewcommand{\arraystretch}{1.0}
\begin{tabular}{@{}lcccc@{}}
\toprule
\textbf{Human Reference} & \textbf{Comp.} & \textbf{Conci.} & \textbf{Faith.} & \textbf{Avg.} \\
\midrule
CNNDM       & 18.50 & 46.92 & 89.16 & 51.52 \\
GovReport   & 30.15 & 22.87 & 83.40 & 45.47 \\
SAMSum      & 29.48 & 60.63 & 88.28 & 59.47 \\
MeetingBank &  6.75 & 30.83 & 69.12 & 35.57 \\
Overall & 21.22 & 40.32 & 82.49 & 48.01 \\
\midrule
Qwen3.5-4B (Base) & 40.47 & 44.48 & 91.61 & 58.85 \\
Qwen3.5-9B (Base) & \textbf{45.80} & \textbf{49.89} & \textbf{92.89} & \textbf{62.86} \\
\bottomrule
\end{tabular}
\end{table}

\vspace{-3pt}
\section{Related Work}
\vspace{1pt}
\noindent\textbf{Multi-Dimensional Summarization Evaluation.} \quad Summary quality is inherently multi-dimensional and cannot be adequately represented by a single similarity score. SummEval \citep{fabbri-etal-2021-summeval} systematized human judgments along coherence, consistency, fluency, and relevance, while FFCI \citep{koto2022ffciframeworkinterpretableautomatic} further distinguished faithfulness, focus, and coverage. More recent benchmarks have broadened multi-dimensional evaluation beyond English news. TofuEval \citep{tang-etal-2024-tofueval} assesses factual consistency, relevance, and completeness in topic-focused conversation summarization, while SEAHORSE \citep{clark-etal-2023-seahorse} provides large-scale multilingual annotations across six quality dimensions. UniSumEval \citep{lee-etal-2024-unisumeval} evaluates completeness, conciseness, and faithfulness across domains, input types, and lengths, whereas MSumBench \citep{min-etal-2025-towards} extends these core dimensions across languages and domains while incorporating domain-specific criteria.

Automatic evaluation methods have evolved from reference similarity toward source-grounded assessment. Similarity based metrics such as BARTScore \citep{NEURIPS2021_e4d2b6e6} and ROUGE \citep{lin-2004-rouge} assess summary quality primarily through agreement with a reference, making omissions, redundancy, and unsupported content difficult to distinguish. QA- and NLI-based methods, such as QAGS \citep{wang-etal-2020-asking}, SummaC \citep{laban-etal-2022-summac}, and AlignScore \citep{zha-etal-2023-alignscore}, directly test whether summary content is supported by the source but remain centered on factual consistency. UniEval \citep{zhong-etal-2022-towards} unifies multiple dimensions through question answering, while G-Eval \citep{liu-etal-2023-g} and GPTScore \citep{fu-etal-2024-gptscore} use prompted LLMs to apply task-specific evaluation criteria. More recent evidence-grounded methods leverage claim checking \citep{scire-etal-2024-fenice,wan-etal-2024-acueval,song-etal-2024-veriscore,yang-etal-2024-fizz,jeong-etal-2025-agent,koupaee-etal-2025-faithful,oh-etal-2025-learning} to enable fine-grained and interpretable evaluation across multiple dimensions: FineSurE \citep{song-etal-2024-finesure} combines key-fact alignment with sentence-level fact verification, while OmniCSEval \citep{zhou2026largescalemultidimensionalempiricalstudy} applies bidirectional fact checking to assess completeness, conciseness, and faithfulness. Building on this paradigm, SumPO uses these fine-grained signals for policy optimization rather than solely for post-hoc evaluation.

\vspace{5pt}
\noindent\textbf{Reinforcement Learning for Text Summarization.} \enspace Early RL summarizers combined maximum-likelihood training with sequence-level metric rewards \citep{paulus-etal-2018-deep} and later optimized multiple rewards for saliency and entailment \citep{pasunuru-bansal-2018-multi}. Subsequent work moved beyond lexical overlap through reference-free learned rewards \citep{bohm-etal-2019-better}, human-preference reward models \citep{NEURIPS2020_1f89885d}, question-answering feedback \citep{gunasekara-etal-2021-using-question}, inverse reward learning \citep{fu-etal-2023-inverse}, and textual-entailment rewards \citep{roit-etal-2023-factually}. Preference-based methods such as MPO \citep{choi-etal-2024-model} further construct training preferences without human feedback. Most directly, MDO \citep{ryu-etal-2024-multi} balances coherence, consistency, relevance, and fluency through minimum-dimension and gradient-projection objectives; FeedSum \citep{song-etal-2025-learning} converts fine-grained multi-dimensional LLM feedback into supervision for SFT and DPO; and HVO \citep{11463162} integrates multiple reward dimensions into GRPO through hypervolume optimization. Despite richer rewards, their optimization signals remain attached to entire summaries, providing no local credit assignment.

\vspace{5pt}
\noindent\textbf{Credit Assignment in Reinforcement Learning.} \ \ \ RUDDER \citep{arjona-medina-etal-2019-rudder} addresses temporal credit assignment through return decomposition. For language models, Fine-Grained RLHF \citep{NEURIPS2023_b8c90b65} learns segment level, aspect-specific reward functions, \citet{NEURIPS2023_4d4a3b6a} derive token-level supervision from sequence preferences, and TLCR \citep{yoon-etal-2024-tlcr} trains a discriminator to produce continuous token-level rewards. Other methods redistribute a holistic reward using reward-model attention or score differences \citep{3692070.3692307,li-etal-2025-red}, derive local rewards from LLM critiques \citep{cao-etal-2024-enhancing}, or shorten the credit horizon through macro actions \citep{chai2025marlhfreinforcementlearninghuman}. More recently, TRAC \citep{chen-xuan-qi-etal-2026-trac} combines relative sentence gains, inter-sentence attention, and a length penalty to construct token-level rewards for training a process reward model. These approaches generally rely on learned reward or value models, heuristic attribution, or additional evaluator calls. In contrast, SumPO reuses the structured fact-level judgments underlying its multi-dimensional reward to compute exact sentence-level Shapley contributions and redistribute the native GRPO advantage. This attribution requires no additional evaluator calls or auxiliary process reward or value models.

\vspace{-5pt}
\section{Conclusion}
\vspace{1pt}
\noindent We present SumPO, a global-to-local policy optimization method for multi-dimensional summarization. SumPO uses exact sentence-level Shapley contributions to redistribute the native GRPO advantage while preserving its sign and mean across tokens within each summary. Across four datasets and two model scales, both partial and full redistribution achieve better overall multi-dimensional performance than GRPO in all eight settings. Partial redistribution yields comparatively balanced gains in completeness and conciseness, whereas full redistribution favors conciseness, often at the cost of completeness. Further analysis reveals that stronger redistribution concentrates key information in fewer, generally longer sentences. These findings suggest that adjusting sentence-level credit assignment provides an effective means of controlling the completeness--conciseness trade-off without changing the global reward function.

\section*{CRediT authorship contribution statement}

\noindent\textbf{Weixiao Zhou:} Writing -- original draft, Visualization, Software, Methodology, Investigation, Formal analysis, Data curation, Conceptualization.
\textbf{Xianfu Cheng:} Validation, Methodology.
\textbf{Zhoujun Li:} Writing -- review \& editing, Supervision, Resources, Funding acquisition.
\textbf{Feifei Zhai:} Writing -- review \& editing, Supervision, Conceptualization.

\section*{Funding}

\noindent This research was supported in part by the National Natural Science Foundation of China (Grant Nos.~62276017, 62406033, U1636211, 61672081) and the State Key Laboratory of Complex \& Critical Software Environment (Grant Nos.\ \mbox{SKLCCSE-2024ZX-18} and \mbox{SKLCCSE-2026ZX-06}).

\section*{Declaration of competing interest}

\noindent The authors declare that they have no known competing financial interests or personal relationships that could have appeared to influence the work reported in this paper.

\section*{Acknowledgements}

\noindent The authors thank the annotators for their time and effort in the human evaluation.

\clearpage
\appendix
\section{Exact Structured Sentence-Level Shapley Computation}
\label{app:sumpo}
This appendix derives the exact sentence-level Shapley values used in Section~\S\ref{sec:local_credit}. Completeness and conciseness admit closed-form solutions, whereas faithfulness is computed by a moment-based dynamic program. All coalition values are reconstructed from the structured decisions for the complete summary, without regenerating coalition summaries or making additional judge calls.

\subsection{Structured Coalition Values}
\label{app:structured_coalition}

For each sentence $s_{k,i}$ in summary $y_k$, define the sentence-level sufficient statistics
\begin{align}
m_{k,i}
&=
\sum_{h=1}^{M}
\mathcal M(f_h,s_{k,i}),
\label{eq:app_matched_key_facts}
\\
e_{k,i}
&=
\mathbb I[m_{k,i}>0],
\label{eq:app_informative_sentence}
\\
U_{k,i}
&=
\sum_{d=1}^{D_{k,i}}
\mathbb I
\left[
\mathcal V(a_{k,i,d},x)=\text{supported}
\right].
\label{eq:app_supported_facts}
\end{align}
Here, $m_{k,i}$ is the number of key facts aligned to sentence $s_{k,i}$, $e_{k,i}$ indicates whether the sentence covers at least one key fact, $D_{k,i}$ is its number of atomic facts, and $U_{k,i}$ is its number of supported atomic facts. Because every key fact is aligned to at most one summary sentence, these statistics satisfy
\begin{equation}
\begin{aligned}
0 \leq \sum_{i=1}^{N_k} m_{k,i} \leq M,
&\qquad
e_{k,i}\in\{0,1\},
\\
D_{k,i}\geq 1,
&\qquad
0\leq U_{k,i}\leq D_{k,i}.
\end{aligned}
\label{eq:app_statistic_constraints}
\end{equation}

For a coalition $S\subseteq\mathcal N_k$, define
\begin{equation}
\begin{aligned}
m_k(S)
&=
\sum_{i\in S}m_{k,i},
&
e_k(S)
&=
\sum_{i\in S}e_{k,i},
\\
D_k(S)
&=
\sum_{i\in S}D_{k,i},
&
U_k(S)
&=
\sum_{i\in S}U_{k,i}.
\end{aligned}
\label{eq:app_coalition_statistics}
\end{equation}
For every non-empty coalition, applying the reward construction from Section~\S\ref{sec:global_reward} to the retained sentences gives
\vspace{-5pt}
\refstepcounter{equation}
\label{eq:app_component_coalition_rewards}
\begin{equation*}
\makebox[\linewidth][l]{%
\resizebox{0.93\linewidth}{!}{$\displaystyle
\begin{aligned}
R_{k,S}^{\text{comp}}
&=
\frac{m_k(S)}{M},
&
R_{k,S}^{\text{conci}}
&=
\frac{e_k(S)}{|S|},
&
R_{k,S}^{\text{faith}}
&=
\frac{U_k(S)}{D_k(S)}.
\end{aligned}
$}%
\hfill\text{(\theequation)}%
}
\end{equation*}
The corresponding coalition game is therefore
\begin{equation}
v_k(S)
=
\begin{cases}
\displaystyle
\operatorname{Avg}
\left(
R_{k,S}^{\text{comp}},
R_{k,S}^{\text{conci}},
R_{k,S}^{\text{faith}}
\right),
& S\neq\varnothing,
\\[6pt]
0,
& S=\varnothing.
\end{cases}
\label{eq:app_coalition_value}
\end{equation}
For the grand coalition,
\refstepcounter{equation}
\begin{equation*}
\makebox[\linewidth][l]{%
\resizebox{0.93\linewidth}{!}{$\displaystyle
\begin{aligned}
R_{k,\mathcal N_k}^{\text{comp}}
&=
R_k^{\text{comp}},
&
R_{k,\mathcal N_k}^{\text{conci}}
&=
R_k^{\text{conci}},
&
R_{k,\mathcal N_k}^{\text{faith}}
&=
R_k^{\text{faith}},
\end{aligned}
$}%
\hfill\text{(\theequation)}%
}
\end{equation*}
and hence
\begin{equation}
v_k(\mathcal N_k)=R_k.
\label{eq:app_grand_coalition}
\end{equation}
Thus, the local sentence contributions exactly attribute the same global reward used by the GRPO estimator.

\subsection{Dimension-Wise Shapley Decomposition}
\label{app:component_shapley}

Let $v_k^{z}$ denote the component coalition game for dimension $z\in\{\text{comp},\text{conci},\text{faith}\}$, where $v_k^{z}(S)=R_{k,S}^{z}$ for $S\neq\varnothing$ and $v_k^{z}(\varnothing)=0$. Since the global coalition value is their arithmetic mean, Shapley linearity gives
\begin{equation}
\phi_{k,i}
=
\operatorname{Avg}
\left(
\phi_{k,i}^{\text{comp}},
\phi_{k,i}^{\text{conci}},
\phi_{k,i}^{\text{faith}}
\right).
\label{eq:app_shapley_linearity}
\end{equation}

For a predecessor coalition of size $r\in\{0,\ldots,N_k-1\}$, define the corresponding Shapley coefficient as
\begin{equation}
\gamma_{k,r}
=
\frac{r!\,(N_k-r-1)!}{N_k!}
=
\frac{1}{N_k\binom{N_k-1}{r}}.
\label{eq:app_shapley_coefficient}
\end{equation}
For each reward dimension, let
\begin{equation}
\Delta_{k,i}^{z}(S)
=
v_k^{z}(S\cup\{i\})
-
v_k^{z}(S).
\end{equation}
The component Shapley value can then be grouped by predecessor-coalition size:
\begin{equation}
\phi_{k,i}^{z}
=
\sum_{r=0}^{N_k-1}
\gamma_{k,r}
\sum_{\substack{
S\subseteq\mathcal N_k\setminus\{i\}\\
|S|=r
}}
\Delta_{k,i}^{z}(S).
\label{eq:app_grouped_shapley}
\end{equation}
Because there are $\binom{N_k-1}{r}$ coalitions of size $r$, all coalitions of any fixed size collectively receive weight
\begin{equation}
\binom{N_k-1}{r}\gamma_{k,r}
=
\frac{1}{N_k}.
\label{eq:app_size_weight}
\end{equation}

\subsection{Closed-Form Completeness and Conciseness Attribution}
\label{app:closed_form_shapley}

\noindent\textbf{Completeness.}\quad For any $S\subseteq\mathcal N_k\setminus\{i\}$,
\begin{equation}
\Delta_{k,i}^{\text{comp}}(S)
=
\frac{m_k(S)+m_{k,i}}{M}
-
\frac{m_k(S)}{M}
=
\frac{m_{k,i}}{M}.
\label{eq:app_completeness_marginal}
\end{equation}
The completeness marginal is independent of the predecessor coalition. Therefore,
\begingroup
\setlength{\fboxrule}{0.4pt}
\begin{equation}
\boxed{
\begin{aligned}
\phi_{k,i}^{\text{comp}}
&=
\frac{m_{k,i}}{M}
\sum_{r=0}^{N_k-1}
\binom{N_k-1}{r}\gamma_{k,r}
\\
&=
\frac{m_{k,i}}{M}
\sum_{r=0}^{N_k-1}
\frac{1}{N_k}
\\
&=
\frac{m_{k,i}}{M}.
\end{aligned}
}
\label{eq:app_completeness_shapley}
\end{equation}
\endgroup
Hence, completeness credit is exactly the fraction of source key facts aligned to the sentence.

\vspace{5pt}
\noindent\textbf{Conciseness.}\quad Let
\begin{equation}
E_k
=
\sum_{j=1}^{N_k}e_{k,j},
\qquad
\mathcal H_{N_k}
=
\sum_{r=1}^{N_k}\frac{1}{r},
\label{eq:app_conciseness_totals}
\end{equation}
where $\mathcal H_{N_k}$ is the $N_k$-th harmonic number. For the empty predecessor coalition,
\begin{equation}
\Delta_{k,i}^{\text{conci}}(\varnothing)
=
e_{k,i}.
\label{eq:app_empty_conciseness_marginal}
\end{equation}
For a non-empty predecessor coalition $S$ with $|S|=r$,
\refstepcounter{equation}
\label{eq:app_conciseness_marginal}
\begin{equation*}
\makebox[\linewidth][l]{%
\resizebox{0.92\linewidth}{!}{$\displaystyle
\Delta_{k,i}^{\text{conci}}(S)
=
\frac{e_k(S)+e_{k,i}}{r+1}
-
\frac{e_k(S)}{r}
=
\frac{e_{k,i}}{r+1}
-
\frac{e_k(S)}{r(r+1)}.
$}%
\hfill\text{(\theequation)}%
}
\end{equation*}

Across all size-$r$ predecessor coalitions,
\begin{equation}
\sum_{\substack{
S\subseteq\mathcal N_k\setminus\{i\}\\
|S|=r
}}
e_k(S)
=
\binom{N_k-2}{r-1}
\left(E_k-e_{k,i}\right).
\label{eq:app_conciseness_subset_sum}
\end{equation}
Equivalently,
\begin{equation}
\frac{
1
}{
\binom{N_k-1}{r}
}
\sum_{\substack{
S\subseteq\mathcal N_k\setminus\{i\}\\
|S|=r
}}
e_k(S)
=
\frac{r}{N_k-1}
\left(E_k-e_{k,i}\right).
\label{eq:app_conciseness_subset_mean}
\end{equation}
Thus, the average marginal contribution among size-$r$ coalitions is
\begin{equation}
\frac{e_{k,i}}{r+1}
-
\frac{E_k-e_{k,i}}{(N_k-1)(r+1)}.
\label{eq:app_conciseness_average_marginal}
\end{equation}
For $N_k>1$, Equation~\eqref{eq:app_size_weight} gives
\begingroup
\setlength{\fboxrule}{0.4pt}
\refstepcounter{equation}
\label{eq:app_conciseness_shapley}
\begin{equation*}
\makebox[\linewidth][l]{%
\resizebox{0.92\linewidth}{!}{$\displaystyle
\boxed{
\begin{aligned}
\phi_{k,i}^{\text{conci}}
&=
\frac{1}{N_k}
\left[
e_{k,i}
+
\sum_{r=1}^{N_k-1}
\left(
\frac{e_{k,i}}{r+1}
-
\frac{E_k-e_{k,i}}{(N_k-1)(r+1)}
\right)
\right]
\\
&=
\frac{1}{N_k}
\left[
e_{k,i}\mathcal H_{N_k}
-
\left(E_k-e_{k,i}\right)
\frac{\mathcal H_{N_k}-1}{N_k-1}
\right].
\end{aligned}
}
$}%
\hfill\text{(\theequation)}%
}
\end{equation*}
\endgroup
For $N_k=1$,
\begin{equation}
\phi_{k,1}^{\text{conci}}=e_{k,1}.
\label{eq:app_single_sentence_conciseness}
\end{equation}
The negative term in Equation~\eqref{eq:app_conciseness_shapley} retains the dilution introduced by a sentence that increases the coalition size without covering any key fact.

\subsection{Exact Faithfulness Attribution by Moment Dynamic Programming}
\label{app:faithfulness_dp}

For a non-empty predecessor coalition $S$, adding sentence $s_{k,i}$ changes faithfulness by
\refstepcounter{equation}
\label{eq:app_faithfulness_marginal}
\begin{equation*}
\makebox[\linewidth][l]{%
\resizebox{0.92\linewidth}{!}{$\displaystyle
\begin{aligned}
\Delta_{k,i}^{\text{faith}}(S)
&=
\frac{U_k(S)+U_{k,i}}{D_k(S)+D_{k,i}}
-
\frac{U_k(S)}{D_k(S)}
\\
&=
\frac{U_{k,i}}{D_k(S)+D_{k,i}}
-
\frac{
D_{k,i}U_k(S)
}{
D_k(S)\left(D_k(S)+D_{k,i}\right)
}.
\end{aligned}
$}%
\hfill\text{(\theequation)}%
}
\end{equation*}
For the empty predecessor coalition,
\begin{equation}
\Delta_{k,i}^{\text{faith}}(\varnothing)
=
\frac{U_{k,i}}{D_{k,i}}.
\label{eq:app_empty_faithfulness_marginal}
\end{equation}

Equation~\eqref{eq:app_faithfulness_marginal} depends on a predecessor coalition only through its total numbers of atomic and supported facts, while its Shapley coefficient additionally depends on the coalition cardinality. For focal sentence $i$, define
\refstepcounter{equation}
\label{eq:app_subset_count}
\begin{equation*}
\makebox[\linewidth][l]{%
\resizebox{0.92\linewidth}{!}{$\displaystyle
\Gamma_{k,i}(r,\ell)
=
\left|
\left\{
S\subseteq\mathcal N_k\setminus\{i\}
:
|S|=r,\;
D_k(S)=\ell
\right\}
\right|.
$}%
\hfill\text{(\theequation)}%
}
\end{equation*}
\vspace{-18.8pt}
\begin{equation}
\Omega_{k,i}(r,\ell)
=
\sum_{\substack{
S\subseteq\mathcal N_k\setminus\{i\}\\
|S|=r,\;D_k(S)=\ell
}}
U_k(S).
\label{eq:app_supported_moment}
\end{equation}
Here, $\Gamma_{k,i}(r,\ell)$ is the number of predecessor coalitions in state $(r,\ell)$, while $\Omega_{k,i}(r,\ell)$ is the sum of their supported-fact totals. Because the faithfulness marginal is linear in $U_k(S)$ once $D_k(S)$ is fixed, these two quantities are sufficient.

Grouping all predecessor coalitions by $(r,\ell)$ gives
\begingroup
\setlength{\fboxrule}{0.4pt}
\refstepcounter{equation}
\label{eq:app_faithfulness_shapley}
\begin{equation*}
\makebox[\linewidth][l]{%
\resizebox{0.92\linewidth}{!}{$\displaystyle
\boxed{
\begin{array}{@{}l@{}}
\displaystyle
\phi_{k,i}^{\text{faith}}
=
\gamma_{k,0}
\frac{U_{k,i}}{D_{k,i}}
\\[3pt]
\displaystyle
{}+
\sum_{r=1}^{N_k-1}
\gamma_{k,r}
\sum_{\ell=1}^{D_k-D_{k,i}}
\left[
\Gamma_{k,i}(r,\ell)
\frac{U_{k,i}}{\ell+D_{k,i}}
-
\frac{
D_{k,i}\Omega_{k,i}(r,\ell)
}{
\ell(\ell+D_{k,i})
}
\right].
\end{array}
}
$}%
\hfill\text{(\theequation)}%
}
\end{equation*}
\endgroup

The required count and first-moment tables can be constructed without enumerating coalitions. Let $(j_1,\ldots,j_{N_k-1})$ be any ordering of the non-focal sentences. After processing the first $h$ sentences, let $\Gamma_{k,i}^{(h)}(r,\ell)$ and $\Omega_{k,i}^{(h)}(r,\ell)$ denote the corresponding partial tables. Initialize
\begin{equation}
\Gamma_{k,i}^{(0)}(0,0)=1,
\qquad
\Omega_{k,i}^{(0)}(0,0)=0,
\label{eq:app_dp_initialization}
\end{equation}
with all other entries equal to zero. When sentence $j_h$ is introduced, the recurrence is
\refstepcounter{equation}
\label{eq:app_count_recurrence}
\begin{equation*}
\makebox[\linewidth][l]{%
\resizebox{0.92\linewidth}{!}{$\displaystyle
\Gamma_{k,i}^{(h)}(r,\ell)
=
\Gamma_{k,i}^{(h-1)}(r,\ell)
+
\Gamma_{k,i}^{(h-1)}
\left(
r-1,\ell-D_{k,j_h}
\right).
$}%
\hfill\text{(\theequation)}%
}
\end{equation*}
\vspace{-20pt}
\refstepcounter{equation}
\label{eq:app_moment_recurrence}
\begin{equation*}
\makebox[\linewidth][l]{%
\resizebox{0.92\linewidth}{!}{$\displaystyle
\begin{aligned}
\Omega_{k,i}^{(h)}(r,\ell)
&=
\Omega_{k,i}^{(h-1)}(r,\ell)
+
\Omega_{k,i}^{(h-1)}
\left(
r-1,\ell-D_{k,j_h}
\right)
\\
&\quad+
U_{k,j_h}
\Gamma_{k,i}^{(h-1)}
\left(
r-1,\ell-D_{k,j_h}
\right).
\end{aligned}
$}%
\hfill\text{(\theequation)}%
}
\end{equation*}
where every out-of-range entry is defined as zero. The first term represents coalitions that exclude $j_h$; the remaining terms represent coalitions formed by adding $j_h$ to a previously constructed coalition. After all non-focal sentences have been processed,
\begin{equation}
\Gamma_{k,i}
=
\Gamma_{k,i}^{(N_k-1)},
\qquad
\Omega_{k,i}
=
\Omega_{k,i}^{(N_k-1)}.
\end{equation}

\subsection{Exact Attribution Algorithms}
\label{app:exact_algorithms}

Algorithm~\ref{alg:faithfulness_dp} implements the recurrence above for one focal sentence. The cardinality loop proceeds in descending order, making the update an in-place $0$--$1$ subset dynamic program.

\makeatletter
\newcommand{\smallalgorithmcaption}{%
  \def\@fs@capt##1##2{%
    {\small\@fs@cfont ##1} {\small ##2}\par
  }%
}
\makeatother

\begin{algorithm}[t]
\smallalgorithmcaption
\small
\caption{Exact faithfulness Shapley value for one sentence}
\label{alg:faithfulness_dp}
\begin{algorithmic}[1]
\Procedure{FaithfulnessDP}{$i,\{(D_{k,j},U_{k,j})\}_{j=1}^{N_k}$}
    \State $L_i\gets D_k-D_{k,i}$
    \State $\Gamma\gets\mathbf 0^{N_k\times(L_i+1)}$
    \State $\Omega\gets\mathbf 0^{N_k\times(L_i+1)}$
    \State $\Gamma[0,0]\gets1$
    \State $p\gets0$;\quad $L\gets0$
    \ForAll{$j\in\mathcal N_k\setminus\{i\}$}
        \For{$r=p,p-1,\ldots,0$}
            \For{$\ell=0,\ldots,L$}
                \State $c\gets\Gamma[r,\ell]$
                \State $u\gets\Omega[r,\ell]$
                \State $\Gamma[r+1,\ell+D_{k,j}]
                \gets
                \Gamma[r+1,\ell+D_{k,j}]+c$
                \State $\Omega[r+1,\ell+D_{k,j}]
                \gets
                \Omega[r+1,\ell+D_{k,j}]
                +u+U_{k,j}c$
            \EndFor
        \EndFor
        \State $p\gets p+1$
        \State $L\gets L+D_{k,j}$
    \EndFor
    \State $\psi\gets U_{k,i}/(N_kD_{k,i})$
    \For{$r=1,\ldots,N_k-1$}
        \State $\gamma\gets
        1/\!\left[N_k\binom{N_k-1}{r}\right]$
        \For{$\ell=1,\ldots,L_i$}
            \State $g\gets
            \Gamma[r,\ell]
            \dfrac{U_{k,i}}{\ell+D_{k,i}}
            -
            \dfrac{
            D_{k,i}\Omega[r,\ell]
            }{
            \ell(\ell+D_{k,i})
            }$
            \State $\psi\gets\psi+\gamma g$
        \EndFor
    \EndFor
    \State \Return $\psi$
\EndProcedure
\end{algorithmic}
\end{algorithm}

Algorithm~\ref{alg:structured_shapley} combines the two closed-form components with the exact faithfulness dynamic program. Faithfulness values are cached by the focal type $(D_{k,i},U_{k,i})$. This reuse is exact because excluding either of two identical focal types leaves the same multiset of non-focal sentence types.

\begin{algorithm}[t]
\smallalgorithmcaption
\small
\caption{Exact structured Shapley attribution for one summary}
\label{alg:structured_shapley}
\begin{algorithmic}[1]
\Require $M$, $N_k$, $R_k$, and
$\{m_{k,i},e_{k,i},D_{k,i},U_{k,i}\}_{i=1}^{N_k}$
\Ensure $\{\phi_{k,i}\}_{i=1}^{N_k}$
\State $E_k\gets\sum_{i=1}^{N_k}e_{k,i}$
\State $\mathcal H_{N_k}\gets
\sum_{r=1}^{N_k}1/r$
\State $\mathcal C\gets\varnothing$
\Comment{faithfulness cache}
\For{$i=1,\ldots,N_k$}
    \State $\phi_{k,i}^{\text{comp}}
    \gets m_{k,i}/M$
    \If{$N_k=1$}
        \State $\phi_{k,i}^{\text{conci}}\gets e_{k,i}$
    \Else
        \State Compute $\phi_{k,i}^{\text{conci}}$
        using Equation~\eqref{eq:app_conciseness_shapley}
    \EndIf
	\If{$(D_{k,i},U_{k,i})\notin\mathcal C$}
    \State $\psi_i\gets
    \Call{FaithfulnessDP}{
    i,\{(D_{k,j},U_{k,j})\}_{j=1}^{N_k}
    }$
    \State $\mathcal C[(D_{k,i},U_{k,i})]
    \gets\psi_i$
    \EndIf
    \State $\phi_{k,i}^{\text{faith}}
    \gets
    \mathcal C[(D_{k,i},U_{k,i})]$
    \State $\phi_{k,i}
    \gets
    \operatorname{Avg}
	\left(
	\phi_{k,i}^{\text{comp}},
	\phi_{k,i}^{\text{conci}},
	\phi_{k,i}^{\text{faith}}
	\right)$
\EndFor
\State \textbf{assert}
$\left|
\sum_{i=1}^{N_k}\phi_{k,i}-R_k
\right|
\leq\varepsilon_{\mathrm{eff}}$
\State \Return $\{\phi_{k,i}\}_{i=1}^{N_k}$
\end{algorithmic}
\end{algorithm}

\subsection{Correctness, Complexity, and Numerical Validation}
\label{app:correctness_complexity}

\noindent\textbf{Correctness.}\quad After processing any $h$ non-focal sentences, $\Gamma_{k,i}^{(h)}(r,\ell)$ equals the number of subsets of those sentences with cardinality $r$ and atomic-fact total $\ell$. Meanwhile, $\Omega_{k,i}^{(h)}(r,\ell)$ equals the sum of the supported-fact totals of those subsets. The claim holds under the initialization in Equation~\eqref{eq:app_dp_initialization}. Each subset after introducing $j_h$ either excludes $j_h$ or is uniquely formed by adding $j_h$ to a previous subset. In the latter case, its supported-fact total increases by $U_{k,j_h}$, producing the final term in Equation~\eqref{eq:app_moment_recurrence}. The claim therefore follows by induction.

After all non-focal sentences have been processed, the two tables equal the quantities in Equations~\eqref{eq:app_subset_count} and~\eqref{eq:app_supported_moment}. Substitution into Equation~\eqref{eq:app_faithfulness_shapley} consequently sums every predecessor coalition's exact marginal contribution with its exact Shapley coefficient. Algorithm~\ref{alg:faithfulness_dp} therefore computes $\phi_{k,i}^{\text{faith}}$ without approximation or coalition enumeration.

Together with the completeness and conciseness closed forms, Shapley linearity yields
\begingroup
\refstepcounter{equation}
\label{eq:app_shapley_efficiency}
\begin{equation*}
\makebox[\linewidth][l]{%
\hspace*{0.05\linewidth}%
\resizebox{0.80\linewidth}{!}{$\displaystyle
\begin{aligned}
\sum_{i=1}^{N_k}\phi_{k,i}
&=
\operatorname{Avg}
\left(
\sum_{i=1}^{N_k}\phi_{k,i}^{\text{comp}},
\sum_{i=1}^{N_k}\phi_{k,i}^{\text{conci}},
\sum_{i=1}^{N_k}\phi_{k,i}^{\text{faith}}
\right)
\\
&=
\operatorname{Avg}
\left(
R_k^{\text{comp}},
R_k^{\text{conci}},
R_k^{\text{faith}}
\right)
=
R_k
\end{aligned}
$}%
\hfill\text{(\theequation)}%
}
\end{equation*}
\endgroup
which recovers the efficiency property in Equation~\eqref{eq:shapley_efficiency}.

\vspace{5pt}
\noindent\textbf{Complexity.}\quad Let
\begin{equation}
\nu_k
=
\left|
\left\{
(D_{k,i},U_{k,i})
:
i\in\mathcal N_k
\right\}
\right|
\end{equation}
be the number of distinct focal sentence types. For one focal type, the dynamic program stores $O(N_kD_k)$ states and processes them across $O(N_k)$ non-focal sentences. Its time and space complexities are therefore
\begin{equation}
O(N_k^2D_k)
\quad\text{and}\quad
O(N_kD_k),
\end{equation}
respectively. Caching identical focal types gives total faithfulness attribution time
\begin{equation}
O(\nu_kN_k^2D_k),
\end{equation}
with worst-case complexity $O(N_k^3D_k)$ when $\nu_k=N_k$. Completeness and conciseness require only $O(N_k)$ time. This replaces the $O(N_k2^{N_k})$ cost of direct exact coalition enumeration. The dependence on the integer total $D_k$ makes the dynamic program pseudo-polynomial in general.

\vspace{5pt}
\noindent\textbf{Boundary Cases and Numerical Validation.}\quad When $N_k=1$, the three component values reduce to
\begingroup
\refstepcounter{equation}
\begin{equation*}
\makebox[\linewidth][l]{%
\resizebox{0.90\linewidth}{!}{$\displaystyle
\phi_{k,1}^{\text{comp}}=R_k^{\text{comp}},
\quad
\phi_{k,1}^{\text{conci}}=R_k^{\text{conci}},
\quad
\phi_{k,1}^{\text{faith}}=R_k^{\text{faith}}.
$}%
\hfill\text{(\theequation)}%
}
\end{equation*}
\endgroup

Therefore, $\phi_{k,1}=R_k$. For multi-sentence summaries, conciseness and faithfulness contributions may be negative when a sentence lowers the corresponding ratio-valued coalition reward; these negative contributions are retained rather than clipped.

The structured solver matches independent exhaustive coalition enumeration on test instances spanning $N_k\in\{1,\ldots,10\}$, with a maximum absolute difference below $5\times10^{-15}$. Hence, the procedure is exact up to floating-point evaluation of the final rational sums.


\clearpage
\begin{thebibliography}{66}
\expandafter\ifx\csname natexlab\endcsname\relax\def\natexlab#1{#1}\fi
\providecommand{\url}[1]{\texttt{#1}}
\providecommand{\href}[2]{#2}
\providecommand{\path}[1]{#1}
\providecommand{\DOIprefix}{doi:}
\providecommand{\ArXivprefix}{arXiv:}
\providecommand{\URLprefix}{URL: }
\providecommand{\Pubmedprefix}{pmid:}
\providecommand{\doi}[1]{\href{http://dx.doi.org/#1}{\path{#1}}}
\providecommand{\Pubmed}[1]{\href{pmid:#1}{\path{#1}}}
\providecommand{\bibinfo}[2]{#2}
\ifx\xfnm\relax \def\xfnm[#1]{\unskip,\space#1}\fi
\bibitem[{Arjona-Medina et~al.(2019)Arjona-Medina, Gillhofer, Widrich,
  Unterthiner, Brandstetter and Hochreiter}]{arjona-medina-etal-2019-rudder}
\bibinfo{author}{Arjona-Medina, J.A.}, \bibinfo{author}{Gillhofer, M.},
  \bibinfo{author}{Widrich, M.}, \bibinfo{author}{Unterthiner, T.},
  \bibinfo{author}{Brandstetter, J.}, \bibinfo{author}{Hochreiter, S.},
  \bibinfo{year}{2019}.
\newblock \bibinfo{title}{{RUDDER}: Return decomposition for delayed rewards},
  in: \bibinfo{booktitle}{Advances in Neural Information Processing Systems},
  \bibinfo{publisher}{Curran Associates, Inc.}. pp.
  \bibinfo{pages}{13544--13555}.
\newblock \URLprefix
  \url{https://proceedings.neurips.cc/paper/2019/hash/16105fb9cc614fc29e1bda00dab60d41-Abstract.html}.
\bibitem[{B{\"o}hm et~al.(2019)B{\"o}hm, Gao, Meyer, Shapira, Dagan and
  Gurevych}]{bohm-etal-2019-better}
\bibinfo{author}{B{\"o}hm, F.}, \bibinfo{author}{Gao, Y.},
  \bibinfo{author}{Meyer, C.M.}, \bibinfo{author}{Shapira, O.},
  \bibinfo{author}{Dagan, I.}, \bibinfo{author}{Gurevych, I.},
  \bibinfo{year}{2019}.
\newblock \bibinfo{title}{Better rewards yield better summaries: Learning to
  summarise without references}, in: \bibinfo{booktitle}{Proceedings of the
  2019 Conference on Empirical Methods in Natural Language Processing and the
  9th International Joint Conference on Natural Language Processing},
  \bibinfo{publisher}{Association for Computational Linguistics}. pp.
  \bibinfo{pages}{3110--3120}.
\newblock \URLprefix \url{https://aclanthology.org/D19-1307/},
  \DOIprefix\doi{10.18653/v1/D19-1307}.
\bibitem[{Cao et~al.(2024)Cao, Shu, Yu, Zhu, Wichers, Liu and
  Meng}]{cao-etal-2024-enhancing}
\bibinfo{author}{Cao, M.}, \bibinfo{author}{Shu, L.}, \bibinfo{author}{Yu, L.},
  \bibinfo{author}{Zhu, Y.}, \bibinfo{author}{Wichers, N.},
  \bibinfo{author}{Liu, Y.}, \bibinfo{author}{Meng, L.}, \bibinfo{year}{2024}.
\newblock \bibinfo{title}{Enhancing reinforcement learning with dense rewards
  from language model critic}, in: \bibinfo{editor}{Al-Onaizan, Y.},
  \bibinfo{editor}{Bansal, M.}, \bibinfo{editor}{Chen, Y.N.} (Eds.),
  \bibinfo{booktitle}{Proceedings of the 2024 Conference on Empirical Methods
  in Natural Language Processing}, \bibinfo{publisher}{Association for
  Computational Linguistics}, \bibinfo{address}{Miami, Florida, USA}. pp.
  \bibinfo{pages}{9119--9138}.
\newblock \URLprefix \url{https://aclanthology.org/2024.emnlp-main.515/},
  \DOIprefix\doi{10.18653/v1/2024.emnlp-main.515}.
\bibitem[{Cao et~al.(2025)Cao, Zhang, Chang and
  Precup}]{cao2025scarshapleycreditassignment}
\bibinfo{author}{Cao, M.}, \bibinfo{author}{Zhang, S.}, \bibinfo{author}{Chang,
  X.W.}, \bibinfo{author}{Precup, D.}, \bibinfo{year}{2025}.
\newblock \bibinfo{title}{Scar: Shapley credit assignment for more efficient
  rlhf}.
\newblock \URLprefix \url{https://arxiv.org/abs/2505.20417},
  \href{http://arxiv.org/abs/2505.20417}{\tt arXiv:2505.20417}.
\bibitem[{Chai et~al.(2025)Chai, Sun, Fang, Wang, Sun and
  Wu}]{chai2025marlhfreinforcementlearninghuman}
\bibinfo{author}{Chai, Y.}, \bibinfo{author}{Sun, H.}, \bibinfo{author}{Fang,
  H.}, \bibinfo{author}{Wang, S.}, \bibinfo{author}{Sun, Y.},
  \bibinfo{author}{Wu, H.}, \bibinfo{year}{2025}.
\newblock \bibinfo{title}{Ma-rlhf: Reinforcement learning from human feedback
  with macro actions}.
\newblock \URLprefix \url{https://arxiv.org/abs/2410.02743},
  \href{http://arxiv.org/abs/2410.02743}{\tt arXiv:2410.02743}.
\bibitem[{Chan et~al.(2024)Chan, Sun, Holt and Van
  Der~Schaar}]{3692070.3692307}
\bibinfo{author}{Chan, A.J.}, \bibinfo{author}{Sun, H.}, \bibinfo{author}{Holt,
  S.}, \bibinfo{author}{Van Der~Schaar, M.}, \bibinfo{year}{2024}.
\newblock \bibinfo{title}{Dense reward for free in reinforcement learning from
  human feedback}, in: \bibinfo{booktitle}{Proceedings of the 41st
  International Conference on Machine Learning}, \bibinfo{publisher}{JMLR.org}.
\bibitem[{Chen et~al.(2026)Chen, Rong, Liao, Wang, Gao and
  Jiang}]{chen-xuan-qi-etal-2026-trac}
\bibinfo{author}{Chen, X.}, \bibinfo{author}{Rong, Z.}, \bibinfo{author}{Liao,
  X.}, \bibinfo{author}{Wang, L.}, \bibinfo{author}{Gao, Y.},
  \bibinfo{author}{Jiang, S.}, \bibinfo{year}{2026}.
\newblock \bibinfo{title}{{TRAC}: Token-level reward assignment for coherent
  abstractive summarization}, in: \bibinfo{editor}{Liakata, M.},
  \bibinfo{editor}{Moreira, V.P.}, \bibinfo{editor}{Zhang, J.},
  \bibinfo{editor}{Jurgens, D.} (Eds.), \bibinfo{booktitle}{Findings of the
  {A}ssociation for {C}omputational {L}inguistics: {ACL} 2026},
  \bibinfo{publisher}{Association for Computational Linguistics},
  \bibinfo{address}{San Diego, California, United States}. pp.
  \bibinfo{pages}{37563--37578}.
\newblock \URLprefix \url{https://aclanthology.org/2026.findings-acl.1873/},
  \DOIprefix\doi{10.18653/v1/2026.findings-acl.1873}.
\bibitem[{Chen et~al.(2025)Chen, Liu, Liu, Xie, Yang, Yuan, Fu, Zhou, Chen,
  Caverlee and Li}]{chen-etal-2025-graphcheck}
\bibinfo{author}{Chen, Y.}, \bibinfo{author}{Liu, H.}, \bibinfo{author}{Liu,
  Y.}, \bibinfo{author}{Xie, J.}, \bibinfo{author}{Yang, R.},
  \bibinfo{author}{Yuan, H.}, \bibinfo{author}{Fu, Y.}, \bibinfo{author}{Zhou,
  P.Y.}, \bibinfo{author}{Chen, Q.}, \bibinfo{author}{Caverlee, J.},
  \bibinfo{author}{Li, I.}, \bibinfo{year}{2025}.
\newblock \bibinfo{title}{{G}raph{C}heck: Breaking long-term text barriers with
  extracted knowledge graph-powered fact-checking}, in: \bibinfo{editor}{Che,
  W.}, \bibinfo{editor}{Nabende, J.}, \bibinfo{editor}{Shutova, E.},
  \bibinfo{editor}{Pilehvar, M.T.} (Eds.), \bibinfo{booktitle}{Proceedings of
  the 63rd Annual Meeting of the Association for Computational Linguistics
  (Volume 1: Long Papers)}, \bibinfo{publisher}{Association for Computational
  Linguistics}, \bibinfo{address}{Vienna, Austria}. pp.
  \bibinfo{pages}{14976--14995}.
\newblock \URLprefix \url{https://aclanthology.org/2025.acl-long.729/},
  \DOIprefix\doi{10.18653/v1/2025.acl-long.729}.
\bibitem[{Choi et~al.(2024)Choi, Chae, Song, Jo and Kim}]{choi-etal-2024-model}
\bibinfo{author}{Choi, J.}, \bibinfo{author}{Chae, K.}, \bibinfo{author}{Song,
  J.}, \bibinfo{author}{Jo, Y.}, \bibinfo{author}{Kim, T.},
  \bibinfo{year}{2024}.
\newblock \bibinfo{title}{Model-based preference optimization in abstractive
  summarization without human feedback}, in: \bibinfo{editor}{Al-Onaizan, Y.},
  \bibinfo{editor}{Bansal, M.}, \bibinfo{editor}{Chen, Y.N.} (Eds.),
  \bibinfo{booktitle}{Proceedings of the 2024 Conference on Empirical Methods
  in Natural Language Processing}, \bibinfo{publisher}{Association for
  Computational Linguistics}, \bibinfo{address}{Miami, Florida, USA}. pp.
  \bibinfo{pages}{18837--18851}.
\newblock \URLprefix \url{https://aclanthology.org/2024.emnlp-main.1048/},
  \DOIprefix\doi{10.18653/v1/2024.emnlp-main.1048}.
\bibitem[{Clark et~al.(2023)Clark, Rijhwani, Gehrmann, Maynez, Aharoni,
  Nikolaev, Sellam, Siddhant, Das and Parikh}]{clark-etal-2023-seahorse}
\bibinfo{author}{Clark, E.}, \bibinfo{author}{Rijhwani, S.},
  \bibinfo{author}{Gehrmann, S.}, \bibinfo{author}{Maynez, J.},
  \bibinfo{author}{Aharoni, R.}, \bibinfo{author}{Nikolaev, V.},
  \bibinfo{author}{Sellam, T.}, \bibinfo{author}{Siddhant, A.},
  \bibinfo{author}{Das, D.}, \bibinfo{author}{Parikh, A.},
  \bibinfo{year}{2023}.
\newblock \bibinfo{title}{{SEAHORSE}: A multilingual, multifaceted dataset for
  summarization evaluation}, in: \bibinfo{editor}{Bouamor, H.},
  \bibinfo{editor}{Pino, J.}, \bibinfo{editor}{Bali, K.} (Eds.),
  \bibinfo{booktitle}{Proceedings of the 2023 Conference on Empirical Methods
  in Natural Language Processing}, \bibinfo{publisher}{Association for
  Computational Linguistics}, \bibinfo{address}{Singapore}. pp.
  \bibinfo{pages}{9397--9413}.
\newblock \URLprefix \url{https://aclanthology.org/2023.emnlp-main.584/},
  \DOIprefix\doi{10.18653/v1/2023.emnlp-main.584}.
\bibitem[{Fabbri et~al.(2022)Fabbri, Wu, Liu and
  Xiong}]{fabbri-etal-2022-qafacteval}
\bibinfo{author}{Fabbri, A.}, \bibinfo{author}{Wu, C.S.}, \bibinfo{author}{Liu,
  W.}, \bibinfo{author}{Xiong, C.}, \bibinfo{year}{2022}.
\newblock \bibinfo{title}{{QAF}act{E}val: Improved {QA}-based factual
  consistency evaluation for summarization}, in: \bibinfo{editor}{Carpuat, M.},
  \bibinfo{editor}{de~Marneffe, M.C.}, \bibinfo{editor}{Meza~Ruiz, I.V.}
  (Eds.), \bibinfo{booktitle}{Proceedings of the 2022 Conference of the North
  American Chapter of the Association for Computational Linguistics: Human
  Language Technologies}, \bibinfo{publisher}{Association for Computational
  Linguistics}, \bibinfo{address}{Seattle, United States}. pp.
  \bibinfo{pages}{2587--2601}.
\newblock \URLprefix \url{https://aclanthology.org/2022.naacl-main.187/},
  \DOIprefix\doi{10.18653/v1/2022.naacl-main.187}.
\bibitem[{Fabbri et~al.(2021)Fabbri, Kry{\'s}ci{\'n}ski, McCann, Xiong, Socher
  and Radev}]{fabbri-etal-2021-summeval}
\bibinfo{author}{Fabbri, A.R.}, \bibinfo{author}{Kry{\'s}ci{\'n}ski, W.},
  \bibinfo{author}{McCann, B.}, \bibinfo{author}{Xiong, C.},
  \bibinfo{author}{Socher, R.}, \bibinfo{author}{Radev, D.},
  \bibinfo{year}{2021}.
\newblock \bibinfo{title}{{S}umm{E}val: Re-evaluating summarization
  evaluation}.
\newblock \bibinfo{journal}{Transactions of the Association for Computational
  Linguistics} \bibinfo{volume}{9}, \bibinfo{pages}{391--409}.
\newblock \URLprefix \url{https://aclanthology.org/2021.tacl-1.24/},
  \DOIprefix\doi{10.1162/tacl_a_00373}.
\bibitem[{Fu et~al.(2024)Fu, Ng, Jiang and Liu}]{fu-etal-2024-gptscore}
\bibinfo{author}{Fu, J.}, \bibinfo{author}{Ng, S.K.}, \bibinfo{author}{Jiang,
  Z.}, \bibinfo{author}{Liu, P.}, \bibinfo{year}{2024}.
\newblock \bibinfo{title}{{GPTS}core: Evaluate as you desire}, in:
  \bibinfo{editor}{Duh, K.}, \bibinfo{editor}{Gomez, H.},
  \bibinfo{editor}{Bethard, S.} (Eds.), \bibinfo{booktitle}{Proceedings of the
  2024 Conference of the North American Chapter of the Association for
  Computational Linguistics: Human Language Technologies (Volume 1: Long
  Papers)}, \bibinfo{publisher}{Association for Computational Linguistics},
  \bibinfo{address}{Mexico City, Mexico}. pp. \bibinfo{pages}{6556--6576}.
\newblock \URLprefix \url{https://aclanthology.org/2024.naacl-long.365/},
  \DOIprefix\doi{10.18653/v1/2024.naacl-long.365}.
\bibitem[{Fu et~al.(2023)Fu, Xiong and Dong}]{fu-etal-2023-inverse}
\bibinfo{author}{Fu, Y.}, \bibinfo{author}{Xiong, D.}, \bibinfo{author}{Dong,
  Y.}, \bibinfo{year}{2023}.
\newblock \bibinfo{title}{Inverse reinforcement learning for text
  summarization}, in: \bibinfo{editor}{Bouamor, H.}, \bibinfo{editor}{Pino,
  J.}, \bibinfo{editor}{Bali, K.} (Eds.), \bibinfo{booktitle}{Findings of the
  Association for Computational Linguistics: EMNLP 2023},
  \bibinfo{publisher}{Association for Computational Linguistics},
  \bibinfo{address}{Singapore}. pp. \bibinfo{pages}{6559--6570}.
\newblock \URLprefix \url{https://aclanthology.org/2023.findings-emnlp.436/},
  \DOIprefix\doi{10.18653/v1/2023.findings-emnlp.436}.
\bibitem[{Gliwa et~al.(2019)Gliwa, Mochol, Biesek and
  Wawer}]{gliwa-etal-2019-samsum}
\bibinfo{author}{Gliwa, B.}, \bibinfo{author}{Mochol, I.},
  \bibinfo{author}{Biesek, M.}, \bibinfo{author}{Wawer, A.},
  \bibinfo{year}{2019}.
\newblock \bibinfo{title}{{SAMS}um corpus: A human-annotated dialogue dataset
  for abstractive summarization}, in: \bibinfo{editor}{Wang, L.},
  \bibinfo{editor}{Cheung, J.C.K.}, \bibinfo{editor}{Carenini, G.},
  \bibinfo{editor}{Liu, F.} (Eds.), \bibinfo{booktitle}{Proceedings of the 2nd
  Workshop on New Frontiers in Summarization}, \bibinfo{publisher}{Association
  for Computational Linguistics}, \bibinfo{address}{Hong Kong, China}. pp.
  \bibinfo{pages}{70--79}.
\newblock \URLprefix \url{https://aclanthology.org/D19-5409/},
  \DOIprefix\doi{10.18653/v1/D19-5409}.
\bibitem[{Gunasekara et~al.(2021)Gunasekara, Feigenblat, Sznajder, Aharonov and
  Joshi}]{gunasekara-etal-2021-using-question}
\bibinfo{author}{Gunasekara, C.}, \bibinfo{author}{Feigenblat, G.},
  \bibinfo{author}{Sznajder, B.}, \bibinfo{author}{Aharonov, R.},
  \bibinfo{author}{Joshi, S.}, \bibinfo{year}{2021}.
\newblock \bibinfo{title}{Using question answering rewards to improve
  abstractive summarization}, in: \bibinfo{editor}{Moens, M.F.},
  \bibinfo{editor}{Huang, X.}, \bibinfo{editor}{Specia, L.},
  \bibinfo{editor}{Yih, S.W.t.} (Eds.), \bibinfo{booktitle}{Findings of the
  Association for Computational Linguistics: EMNLP 2021},
  \bibinfo{publisher}{Association for Computational Linguistics},
  \bibinfo{address}{Punta Cana, Dominican Republic}. pp.
  \bibinfo{pages}{518--526}.
\newblock \URLprefix \url{https://aclanthology.org/2021.findings-emnlp.47/},
  \DOIprefix\doi{10.18653/v1/2021.findings-emnlp.47}.
\bibitem[{Guo et~al.(2025)Guo, Yang, Zhang, Song, Wang, Zhu, Xu, Zhang, Ma, Bi,
  Zhang, Yu, Wu, Wu, Gou, Shao, Li, Gao, Liu, Xue, Wang, Wu, Feng, Lu, Zhao,
  Deng, Ruan, Dai, Chen, Ji, Li, Lin, Dai, Luo, Hao, Chen, Li, Zhang, Xu, Ding,
  Gao, Qu, Li, Guo, Li, Chen, Yuan, Tu, Qiu, Li, Cai, Ni, Liang, Chen, Dong,
  Hu, You, Gao, Guan, Huang, Yu, Wang, Zhang, Zhao, Wang, Zhang, Xu, Xia,
  Zhang, Zhang, Tang, Zhou, Li, Wang, Li, Tian, Huang, Zhang, Wang, Chen, Du,
  Ge, Zhang, Pan, Wang, Chen, Jin, Chen, Lu, Zhou, Chen, Ye, Wang, Yu, Zhou,
  Pan, Li, Zhou, Wu, Yun, Pei, Sun, Wang, Zeng, Liu, Liang, Gao, Yu, Zhang,
  Xiao, An, Liu, Wang, Chen, Nie, Cheng, Liu, Xie, Liu, Yang, Li, Su, Lin, Li,
  Jin, Shen, Chen, Sun, Wang, Song, Zhou, Wang, Shan, Li, Wang, Wei, Zhang, Xu,
  Li, Zhao, Sun, Wang, Yu, Zhang, Shi, Xiong, He, Piao, Wang, Tan, Ma, Liu,
  Guo, Ou, Wang, Gong, Zou, He, Xiong, Luo, You, Liu, Zhou, Zhu, Huang, Li,
  Zheng, Zhu, Ma, Tang, Zha, Yan, Ren, Ren, Sha, Fu, Xu, Xie, Zhang, Hao, Ma,
  Yan, Wu, Gu, Zhu, Liu, Li, Xie, Song, Pan, Huang, Xu, Zhang and
  Zhang}]{Guo_2025}
\bibinfo{author}{Guo, D.}, \bibinfo{author}{Yang, D.}, \bibinfo{author}{Zhang,
  H.}, \bibinfo{author}{Song, J.}, \bibinfo{author}{Wang, P.},
  \bibinfo{author}{Zhu, Q.}, \bibinfo{author}{Xu, R.}, \bibinfo{author}{Zhang,
  R.}, \bibinfo{author}{Ma, S.}, \bibinfo{author}{Bi, X.},
  \bibinfo{author}{Zhang, X.}, \bibinfo{author}{Yu, X.}, \bibinfo{author}{Wu,
  Y.}, \bibinfo{author}{Wu, Z.F.}, \bibinfo{author}{Gou, Z.},
  \bibinfo{author}{Shao, Z.}, \bibinfo{author}{Li, Z.}, \bibinfo{author}{Gao,
  Z.}, \bibinfo{author}{Liu, A.}, \bibinfo{author}{Xue, B.},
  \bibinfo{author}{Wang, B.}, \bibinfo{author}{Wu, B.}, \bibinfo{author}{Feng,
  B.}, \bibinfo{author}{Lu, C.}, \bibinfo{author}{Zhao, C.},
  \bibinfo{author}{Deng, C.}, \bibinfo{author}{Ruan, C.}, \bibinfo{author}{Dai,
  D.}, \bibinfo{author}{Chen, D.}, \bibinfo{author}{Ji, D.},
  \bibinfo{author}{Li, E.}, \bibinfo{author}{Lin, F.}, \bibinfo{author}{Dai,
  F.}, \bibinfo{author}{Luo, F.}, \bibinfo{author}{Hao, G.},
  \bibinfo{author}{Chen, G.}, \bibinfo{author}{Li, G.}, \bibinfo{author}{Zhang,
  H.}, \bibinfo{author}{Xu, H.}, \bibinfo{author}{Ding, H.},
  \bibinfo{author}{Gao, H.}, \bibinfo{author}{Qu, H.}, \bibinfo{author}{Li,
  H.}, \bibinfo{author}{Guo, J.}, \bibinfo{author}{Li, J.},
  \bibinfo{author}{Chen, J.}, \bibinfo{author}{Yuan, J.}, \bibinfo{author}{Tu,
  J.}, \bibinfo{author}{Qiu, J.}, \bibinfo{author}{Li, J.},
  \bibinfo{author}{Cai, J.L.}, \bibinfo{author}{Ni, J.},
  \bibinfo{author}{Liang, J.}, \bibinfo{author}{Chen, J.},
  \bibinfo{author}{Dong, K.}, \bibinfo{author}{Hu, K.}, \bibinfo{author}{You,
  K.}, \bibinfo{author}{Gao, K.}, \bibinfo{author}{Guan, K.},
  \bibinfo{author}{Huang, K.}, \bibinfo{author}{Yu, K.}, \bibinfo{author}{Wang,
  L.}, \bibinfo{author}{Zhang, L.}, \bibinfo{author}{Zhao, L.},
  \bibinfo{author}{Wang, L.}, \bibinfo{author}{Zhang, L.}, \bibinfo{author}{Xu,
  L.}, \bibinfo{author}{Xia, L.}, \bibinfo{author}{Zhang, M.},
  \bibinfo{author}{Zhang, M.}, \bibinfo{author}{Tang, M.},
  \bibinfo{author}{Zhou, M.}, \bibinfo{author}{Li, M.}, , \bibinfo{year}{2025}.
\newblock \bibinfo{title}{Deepseek-r1 incentivizes reasoning in llms through
  reinforcement learning}.
\newblock \bibinfo{journal}{Nature} \bibinfo{volume}{645},
  \bibinfo{pages}{633{\char226\char128\char147}638}.
\newblock \URLprefix \url{http://dx.doi.org/10.1038/s41586-025-09422-z},
  \DOIprefix\doi{10.1038/s41586-025-09422-z}.
\bibitem[{Hu et~al.(2023)Hu, Ganter, Deilamsalehy, Dernoncourt, Foroosh and
  Liu}]{hu-etal-2023-meetingbank}
\bibinfo{author}{Hu, Y.}, \bibinfo{author}{Ganter, T.},
  \bibinfo{author}{Deilamsalehy, H.}, \bibinfo{author}{Dernoncourt, F.},
  \bibinfo{author}{Foroosh, H.}, \bibinfo{author}{Liu, F.},
  \bibinfo{year}{2023}.
\newblock \bibinfo{title}{{M}eeting{B}ank: A benchmark dataset for meeting
  summarization}, in: \bibinfo{editor}{Rogers, A.},
  \bibinfo{editor}{Boyd-Graber, J.}, \bibinfo{editor}{Okazaki, N.} (Eds.),
  \bibinfo{booktitle}{Proceedings of the 61st Annual Meeting of the Association
  for Computational Linguistics (Volume 1: Long Papers)},
  \bibinfo{publisher}{Association for Computational Linguistics},
  \bibinfo{address}{Toronto, Canada}. pp. \bibinfo{pages}{16409--16423}.
\newblock \URLprefix \url{https://aclanthology.org/2023.acl-long.906/},
  \DOIprefix\doi{10.18653/v1/2023.acl-long.906}.
\bibitem[{Huang et~al.(2021)Huang, Cao, Parulian, Ji and
  Wang}]{huang-etal-2021-efficient}
\bibinfo{author}{Huang, L.}, \bibinfo{author}{Cao, S.},
  \bibinfo{author}{Parulian, N.}, \bibinfo{author}{Ji, H.},
  \bibinfo{author}{Wang, L.}, \bibinfo{year}{2021}.
\newblock \bibinfo{title}{Efficient attentions for long document
  summarization}, in: \bibinfo{editor}{Toutanova, K.},
  \bibinfo{editor}{Rumshisky, A.}, \bibinfo{editor}{Zettlemoyer, L.},
  \bibinfo{editor}{Hakkani-Tur, D.}, \bibinfo{editor}{Beltagy, I.},
  \bibinfo{editor}{Bethard, S.}, \bibinfo{editor}{Cotterell, R.},
  \bibinfo{editor}{Chakraborty, T.}, \bibinfo{editor}{Zhou, Y.} (Eds.),
  \bibinfo{booktitle}{Proceedings of the 2021 Conference of the North American
  Chapter of the Association for Computational Linguistics: Human Language
  Technologies}, \bibinfo{publisher}{Association for Computational
  Linguistics}, \bibinfo{address}{Online}. pp. \bibinfo{pages}{1419--1436}.
\newblock \URLprefix \url{https://aclanthology.org/2021.naacl-main.112/},
  \DOIprefix\doi{10.18653/v1/2021.naacl-main.112}.
\bibitem[{Jeong et~al.(2025)Jeong, Kim, Hwang and Kim}]{jeong-etal-2025-agent}
\bibinfo{author}{Jeong, Y.}, \bibinfo{author}{Kim, M.}, \bibinfo{author}{Hwang,
  S.w.}, \bibinfo{author}{Kim, B.H.}, \bibinfo{year}{2025}.
\newblock \bibinfo{title}{Agent-as-judge for factual summarization of long
  narratives}, in: \bibinfo{editor}{Christodoulopoulos, C.},
  \bibinfo{editor}{Chakraborty, T.}, \bibinfo{editor}{Rose, C.},
  \bibinfo{editor}{Peng, V.} (Eds.), \bibinfo{booktitle}{Proceedings of the
  2025 Conference on Empirical Methods in Natural Language Processing},
  \bibinfo{publisher}{Association for Computational Linguistics},
  \bibinfo{address}{Suzhou, China}. pp. \bibinfo{pages}{23591--23608}.
\newblock \URLprefix \url{https://aclanthology.org/2025.emnlp-main.1204/},
  \DOIprefix\doi{10.18653/v1/2025.emnlp-main.1204}.
\bibitem[{Koto et~al.(2022)Koto, Baldwin and
  Lau}]{koto2022ffciframeworkinterpretableautomatic}
\bibinfo{author}{Koto, F.}, \bibinfo{author}{Baldwin, T.},
  \bibinfo{author}{Lau, J.H.}, \bibinfo{year}{2022}.
\newblock \bibinfo{title}{Ffci: A framework for interpretable automatic
  evaluation of summarization}.
\newblock \URLprefix \url{https://arxiv.org/abs/2011.13662},
  \href{http://arxiv.org/abs/2011.13662}{\tt arXiv:2011.13662}.
\bibitem[{Koupaee et~al.(2025)Koupaee, Vincent, Mansour, Shalyminov, He, Song,
  Shu, He, Nian, Wong, Han and Su}]{koupaee-etal-2025-faithful}
\bibinfo{author}{Koupaee, M.}, \bibinfo{author}{Vincent, J.W.},
  \bibinfo{author}{Mansour, S.}, \bibinfo{author}{Shalyminov, I.},
  \bibinfo{author}{He, H.}, \bibinfo{author}{Song, H.}, \bibinfo{author}{Shu,
  R.}, \bibinfo{author}{He, J.}, \bibinfo{author}{Nian, Y.},
  \bibinfo{author}{Wong, A.W.m.}, \bibinfo{author}{Han, K.J.},
  \bibinfo{author}{Su, H.}, \bibinfo{year}{2025}.
\newblock \bibinfo{title}{Faithful, unfaithful or ambiguous? multi-agent debate
  with initial stance for summary evaluation}, in: \bibinfo{editor}{Chiruzzo,
  L.}, \bibinfo{editor}{Ritter, A.}, \bibinfo{editor}{Wang, L.} (Eds.),
  \bibinfo{booktitle}{Proceedings of the 2025 Conference of the Nations of the
  Americas Chapter of the Association for Computational Linguistics: Human
  Language Technologies (Volume 1: Long Papers)},
  \bibinfo{publisher}{Association for Computational Linguistics},
  \bibinfo{address}{Albuquerque, New Mexico}. pp.
  \bibinfo{pages}{12209--12246}.
\newblock \URLprefix \url{https://aclanthology.org/2025.naacl-long.609/},
  \DOIprefix\doi{10.18653/v1/2025.naacl-long.609}.
\bibitem[{Laban et~al.(2022)Laban, Schnabel, Bennett and
  Hearst}]{laban-etal-2022-summac}
\bibinfo{author}{Laban, P.}, \bibinfo{author}{Schnabel, T.},
  \bibinfo{author}{Bennett, P.N.}, \bibinfo{author}{Hearst, M.A.},
  \bibinfo{year}{2022}.
\newblock \bibinfo{title}{{S}umma{C}: Re-visiting {NLI}-based models for
  inconsistency detection in summarization}.
\newblock \bibinfo{journal}{Transactions of the Association for Computational
  Linguistics} \bibinfo{volume}{10}, \bibinfo{pages}{163--177}.
\newblock \URLprefix \url{https://aclanthology.org/2022.tacl-1.10/},
  \DOIprefix\doi{10.1162/tacl_a_00453}.
\bibitem[{Lee et~al.(2024)Lee, Yun, Cai, Su and
  Song}]{lee-etal-2024-unisumeval}
\bibinfo{author}{Lee, Y.}, \bibinfo{author}{Yun, T.}, \bibinfo{author}{Cai,
  J.}, \bibinfo{author}{Su, H.}, \bibinfo{author}{Song, H.},
  \bibinfo{year}{2024}.
\newblock \bibinfo{title}{{U}ni{S}um{E}val: Towards unified, fine-grained,
  multi-dimensional summarization evaluation for {LLM}s}, in:
  \bibinfo{editor}{Al-Onaizan, Y.}, \bibinfo{editor}{Bansal, M.},
  \bibinfo{editor}{Chen, Y.N.} (Eds.), \bibinfo{booktitle}{Findings of the
  Association for Computational Linguistics: EMNLP 2024},
  \bibinfo{publisher}{Association for Computational Linguistics},
  \bibinfo{address}{Miami, Florida, USA}. pp. \bibinfo{pages}{3941--3960}.
\newblock \URLprefix \url{https://aclanthology.org/2024.findings-emnlp.227/},
  \DOIprefix\doi{10.18653/v1/2024.findings-emnlp.227}.
\bibitem[{Li et~al.(2025)Li, Li, Chang, Kuang, Chen, Zhou and
  Yang}]{li-etal-2025-red}
\bibinfo{author}{Li, J.}, \bibinfo{author}{Li, L.}, \bibinfo{author}{Chang,
  T.W.}, \bibinfo{author}{Kuang, K.}, \bibinfo{author}{Chen, L.},
  \bibinfo{author}{Zhou, J.}, \bibinfo{author}{Yang, C.}, \bibinfo{year}{2025}.
\newblock \bibinfo{title}{{RED}: Unleashing token-level rewards from holistic
  feedback via reward redistribution}, in: \bibinfo{editor}{Christodoulopoulos,
  C.}, \bibinfo{editor}{Chakraborty, T.}, \bibinfo{editor}{Rose, C.},
  \bibinfo{editor}{Peng, V.} (Eds.), \bibinfo{booktitle}{Proceedings of the
  2025 Conference on Empirical Methods in Natural Language Processing},
  \bibinfo{publisher}{Association for Computational Linguistics},
  \bibinfo{address}{Suzhou, China}. pp. \bibinfo{pages}{4993--5022}.
\newblock \URLprefix \url{https://aclanthology.org/2025.emnlp-main.252/},
  \DOIprefix\doi{10.18653/v1/2025.emnlp-main.252}.
\bibitem[{Lin(2004)}]{lin-2004-rouge}
\bibinfo{author}{Lin, C.Y.}, \bibinfo{year}{2004}.
\newblock \bibinfo{title}{{ROUGE}: A package for automatic evaluation of
  summaries}, in: \bibinfo{booktitle}{Text Summarization Branches Out},
  \bibinfo{publisher}{Association for Computational Linguistics},
  \bibinfo{address}{Barcelona, Spain}. pp. \bibinfo{pages}{74--81}.
\newblock \URLprefix \url{https://aclanthology.org/W04-1013/}.
\bibitem[{Liu et~al.(2023a)Liu, Fabbri, Liu, Zhao, Nan, Han, Han, Joty, Wu,
  Xiong and Radev}]{liu-etal-2023-revisiting}
\bibinfo{author}{Liu, Y.}, \bibinfo{author}{Fabbri, A.}, \bibinfo{author}{Liu,
  P.}, \bibinfo{author}{Zhao, Y.}, \bibinfo{author}{Nan, L.},
  \bibinfo{author}{Han, R.}, \bibinfo{author}{Han, S.}, \bibinfo{author}{Joty,
  S.}, \bibinfo{author}{Wu, C.S.}, \bibinfo{author}{Xiong, C.},
  \bibinfo{author}{Radev, D.}, \bibinfo{year}{2023}a.
\newblock \bibinfo{title}{Revisiting the gold standard: Grounding summarization
  evaluation with robust human evaluation}, in: \bibinfo{editor}{Rogers, A.},
  \bibinfo{editor}{Boyd-Graber, J.}, \bibinfo{editor}{Okazaki, N.} (Eds.),
  \bibinfo{booktitle}{Proceedings of the 61st Annual Meeting of the Association
  for Computational Linguistics (Volume 1: Long Papers)},
  \bibinfo{publisher}{Association for Computational Linguistics},
  \bibinfo{address}{Toronto, Canada}. pp. \bibinfo{pages}{4140--4170}.
\newblock \URLprefix \url{https://aclanthology.org/2023.acl-long.228/},
  \DOIprefix\doi{10.18653/v1/2023.acl-long.228}.
\bibitem[{Liu et~al.(2023b)Liu, Iter, Xu, Wang, Xu and Zhu}]{liu-etal-2023-g}
\bibinfo{author}{Liu, Y.}, \bibinfo{author}{Iter, D.}, \bibinfo{author}{Xu,
  Y.}, \bibinfo{author}{Wang, S.}, \bibinfo{author}{Xu, R.},
  \bibinfo{author}{Zhu, C.}, \bibinfo{year}{2023}b.
\newblock \bibinfo{title}{{G}-eval: {NLG} evaluation using gpt-4 with better
  human alignment}, in: \bibinfo{editor}{Bouamor, H.}, \bibinfo{editor}{Pino,
  J.}, \bibinfo{editor}{Bali, K.} (Eds.), \bibinfo{booktitle}{Proceedings of
  the 2023 Conference on Empirical Methods in Natural Language Processing},
  \bibinfo{publisher}{Association for Computational Linguistics},
  \bibinfo{address}{Singapore}. pp. \bibinfo{pages}{2511--2522}.
\newblock \URLprefix \url{https://aclanthology.org/2023.emnlp-main.153/},
  \DOIprefix\doi{10.18653/v1/2023.emnlp-main.153}.
\bibitem[{Loshchilov and
  Hutter(2019)}]{loshchilov2019decoupledweightdecayregularization}
\bibinfo{author}{Loshchilov, I.}, \bibinfo{author}{Hutter, F.},
  \bibinfo{year}{2019}.
\newblock \bibinfo{title}{Decoupled weight decay regularization}.
\newblock \URLprefix \url{https://arxiv.org/abs/1711.05101},
  \href{http://arxiv.org/abs/1711.05101}{\tt arXiv:1711.05101}.
\bibitem[{Lundberg and Lee(2017)}]{NIPS2017_8a20a862}
\bibinfo{author}{Lundberg, S.M.}, \bibinfo{author}{Lee, S.I.},
  \bibinfo{year}{2017}.
\newblock \bibinfo{title}{A unified approach to interpreting model
  predictions}, in: \bibinfo{editor}{Guyon, I.}, \bibinfo{editor}{Luxburg,
  U.V.}, \bibinfo{editor}{Bengio, S.}, \bibinfo{editor}{Wallach, H.},
  \bibinfo{editor}{Fergus, R.}, \bibinfo{editor}{Vishwanathan, S.},
  \bibinfo{editor}{Garnett, R.} (Eds.), \bibinfo{booktitle}{Advances in Neural
  Information Processing Systems}, \bibinfo{publisher}{Curran Associates, Inc.}
\newblock \URLprefix
  \url{https://proceedings.neurips.cc/paper_files/paper/2017/file/8a20a8621978632d76c43dfd28b67767-Paper.pdf}.
\bibitem[{Min et~al.(2025)Min, Lee, Ban, Deng, Kim, Yun, Su, Cai and
  Song}]{min-etal-2025-towards}
\bibinfo{author}{Min, H.}, \bibinfo{author}{Lee, Y.}, \bibinfo{author}{Ban,
  M.}, \bibinfo{author}{Deng, J.}, \bibinfo{author}{Kim, N.H.Y.},
  \bibinfo{author}{Yun, T.}, \bibinfo{author}{Su, H.}, \bibinfo{author}{Cai,
  J.}, \bibinfo{author}{Song, H.}, \bibinfo{year}{2025}.
\newblock \bibinfo{title}{Towards multi-dimensional evaluation of {LLM}
  summarization across domains and languages}, in: \bibinfo{editor}{Che, W.},
  \bibinfo{editor}{Nabende, J.}, \bibinfo{editor}{Shutova, E.},
  \bibinfo{editor}{Pilehvar, M.T.} (Eds.), \bibinfo{booktitle}{Proceedings of
  the 63rd Annual Meeting of the Association for Computational Linguistics
  (Volume 1: Long Papers)}, \bibinfo{publisher}{Association for Computational
  Linguistics}, \bibinfo{address}{Vienna, Austria}. pp.
  \bibinfo{pages}{14417--14450}.
\newblock \URLprefix \url{https://aclanthology.org/2025.acl-long.702/},
  \DOIprefix\doi{10.18653/v1/2025.acl-long.702}.
\bibitem[{Min et~al.(2023)Min, Krishna, Lyu, Lewis, Yih, Koh, Iyyer,
  Zettlemoyer and Hajishirzi}]{min-etal-2023-factscore}
\bibinfo{author}{Min, S.}, \bibinfo{author}{Krishna, K.}, \bibinfo{author}{Lyu,
  X.}, \bibinfo{author}{Lewis, M.}, \bibinfo{author}{Yih, W.t.},
  \bibinfo{author}{Koh, P.}, \bibinfo{author}{Iyyer, M.},
  \bibinfo{author}{Zettlemoyer, L.}, \bibinfo{author}{Hajishirzi, H.},
  \bibinfo{year}{2023}.
\newblock \bibinfo{title}{{FA}ct{S}core: Fine-grained atomic evaluation of
  factual precision in long form text generation}, in:
  \bibinfo{editor}{Bouamor, H.}, \bibinfo{editor}{Pino, J.},
  \bibinfo{editor}{Bali, K.} (Eds.), \bibinfo{booktitle}{Proceedings of the
  2023 Conference on Empirical Methods in Natural Language Processing},
  \bibinfo{publisher}{Association for Computational Linguistics},
  \bibinfo{address}{Singapore}. pp. \bibinfo{pages}{12076--12100}.
\newblock \URLprefix \url{https://aclanthology.org/2023.emnlp-main.741/},
  \DOIprefix\doi{10.18653/v1/2023.emnlp-main.741}.
\bibitem[{Nallapati et~al.(2016)Nallapati, Zhou, dos Santos,
  Gu{\ensuremath{\dot{}}}l{\c{c}}ehre and
  Xiang}]{nallapati-etal-2016-abstractive}
\bibinfo{author}{Nallapati, R.}, \bibinfo{author}{Zhou, B.},
  \bibinfo{author}{dos Santos, C.},
  \bibinfo{author}{Gu{\ensuremath{\dot{}}}l{\c{c}}ehre, {\c{C}}.},
  \bibinfo{author}{Xiang, B.}, \bibinfo{year}{2016}.
\newblock \bibinfo{title}{Abstractive text summarization using
  sequence-to-sequence {RNN}s and beyond}, in: \bibinfo{editor}{Riezler, S.},
  \bibinfo{editor}{Goldberg, Y.} (Eds.), \bibinfo{booktitle}{Proceedings of the
  20th {SIGNLL} Conference on Computational Natural Language Learning},
  \bibinfo{publisher}{Association for Computational Linguistics},
  \bibinfo{address}{Berlin, Germany}. pp. \bibinfo{pages}{280--290}.
\newblock \URLprefix \url{https://aclanthology.org/K16-1028/},
  \DOIprefix\doi{10.18653/v1/K16-1028}.
\bibitem[{Oh et~al.(2025)Oh, Choi, Kim, Yun and Song}]{oh-etal-2025-learning}
\bibinfo{author}{Oh, J.}, \bibinfo{author}{Choi, J.}, \bibinfo{author}{Kim,
  N.H.Y.}, \bibinfo{author}{Yun, T.}, \bibinfo{author}{Song, H.},
  \bibinfo{year}{2025}.
\newblock \bibinfo{title}{Learning to verify summary facts with fine-grained
  {LLM} feedback}, in: \bibinfo{editor}{Rambow, O.}, \bibinfo{editor}{Wanner,
  L.}, \bibinfo{editor}{Apidianaki, M.}, \bibinfo{editor}{Al-Khalifa, H.},
  \bibinfo{editor}{Eugenio, B.D.}, \bibinfo{editor}{Schockaert, S.} (Eds.),
  \bibinfo{booktitle}{Proceedings of the 31st International Conference on
  Computational Linguistics}, \bibinfo{publisher}{Association for Computational
  Linguistics}, \bibinfo{address}{Abu Dhabi, UAE}. pp.
  \bibinfo{pages}{230--242}.
\newblock \URLprefix \url{https://aclanthology.org/2025.coling-main.16/}.
\bibitem[{Pasunuru and Bansal(2018)}]{pasunuru-bansal-2018-multi}
\bibinfo{author}{Pasunuru, R.}, \bibinfo{author}{Bansal, M.},
  \bibinfo{year}{2018}.
\newblock \bibinfo{title}{Multi-reward reinforced summarization with saliency
  and entailment}, in: \bibinfo{booktitle}{Proceedings of the 2018 Conference
  of the North American Chapter of the Association for Computational
  Linguistics: Human Language Technologies, Volume 2 (Short Papers)},
  \bibinfo{publisher}{Association for Computational Linguistics}. pp.
  \bibinfo{pages}{646--653}.
\newblock \URLprefix \url{https://aclanthology.org/N18-2102/},
  \DOIprefix\doi{10.18653/v1/N18-2102}.
\bibitem[{Paulus et~al.(2018)Paulus, Xiong and Socher}]{paulus-etal-2018-deep}
\bibinfo{author}{Paulus, R.}, \bibinfo{author}{Xiong, C.},
  \bibinfo{author}{Socher, R.}, \bibinfo{year}{2018}.
\newblock \bibinfo{title}{A deep reinforced model for abstractive
  summarization}, in: \bibinfo{booktitle}{International Conference on Learning
  Representations}.
\newblock \URLprefix \url{https://openreview.net/forum?id=HkAClQgA-}.
\bibitem[{Rafailov et~al.(2023)Rafailov, Sharma, Mitchell, Manning, Ermon and
  Finn}]{NEURIPS2023_a85b405e}
\bibinfo{author}{Rafailov, R.}, \bibinfo{author}{Sharma, A.},
  \bibinfo{author}{Mitchell, E.}, \bibinfo{author}{Manning, C.D.},
  \bibinfo{author}{Ermon, S.}, \bibinfo{author}{Finn, C.},
  \bibinfo{year}{2023}.
\newblock \bibinfo{title}{Direct preference optimization: Your language model
  is secretly a reward model}, in: \bibinfo{editor}{Oh, A.},
  \bibinfo{editor}{Naumann, T.}, \bibinfo{editor}{Globerson, A.},
  \bibinfo{editor}{Saenko, K.}, \bibinfo{editor}{Hardt, M.},
  \bibinfo{editor}{Levine, S.} (Eds.), \bibinfo{booktitle}{Advances in Neural
  Information Processing Systems}, \bibinfo{publisher}{Curran Associates,
  Inc.}. pp. \bibinfo{pages}{53728--53741}.
\newblock \URLprefix
  \url{https://proceedings.neurips.cc/paper_files/paper/2023/file/a85b405ed65c6477a4fe8302b5e06ce7-Paper-Conference.pdf},
  \DOIprefix\doi{10.52202/075280-2338}.
\bibitem[{Roit et~al.(2023)Roit, Ferret, Shani, Aharoni, Cideron, Dadashi,
  Geist, Girgin, Hussenot, Keller, Momchev, Ramos~Garea, Stanczyk, Vieillard,
  Bachem, Elidan, Hassidim, Pietquin and Szpektor}]{roit-etal-2023-factually}
\bibinfo{author}{Roit, P.}, \bibinfo{author}{Ferret, J.},
  \bibinfo{author}{Shani, L.}, \bibinfo{author}{Aharoni, R.},
  \bibinfo{author}{Cideron, G.}, \bibinfo{author}{Dadashi, R.},
  \bibinfo{author}{Geist, M.}, \bibinfo{author}{Girgin, S.},
  \bibinfo{author}{Hussenot, L.}, \bibinfo{author}{Keller, O.},
  \bibinfo{author}{Momchev, N.}, \bibinfo{author}{Ramos~Garea, S.},
  \bibinfo{author}{Stanczyk, P.}, \bibinfo{author}{Vieillard, N.},
  \bibinfo{author}{Bachem, O.}, \bibinfo{author}{Elidan, G.},
  \bibinfo{author}{Hassidim, A.}, \bibinfo{author}{Pietquin, O.},
  \bibinfo{author}{Szpektor, I.}, \bibinfo{year}{2023}.
\newblock \bibinfo{title}{Factually consistent summarization via reinforcement
  learning with textual entailment feedback}, in:
  \bibinfo{booktitle}{Proceedings of the 61st Annual Meeting of the Association
  for Computational Linguistics (Volume 1: Long Papers)},
  \bibinfo{publisher}{Association for Computational Linguistics}. pp.
  \bibinfo{pages}{6252--6272}.
\newblock \URLprefix \url{https://aclanthology.org/2023.acl-long.344/},
  \DOIprefix\doi{10.18653/v1/2023.acl-long.344}.
\bibitem[{Ryu et~al.(2024)Ryu, Do, Kim, Lee and Ok}]{ryu-etal-2024-multi}
\bibinfo{author}{Ryu, S.}, \bibinfo{author}{Do, H.}, \bibinfo{author}{Kim, Y.},
  \bibinfo{author}{Lee, G.}, \bibinfo{author}{Ok, J.}, \bibinfo{year}{2024}.
\newblock \bibinfo{title}{Multi-dimensional optimization for text summarization
  via reinforcement learning}, in: \bibinfo{booktitle}{Proceedings of the 62nd
  Annual Meeting of the Association for Computational Linguistics (Volume 1:
  Long Papers)}, \bibinfo{publisher}{Association for Computational
  Linguistics}. pp. \bibinfo{pages}{5858--5871}.
\newblock \URLprefix \url{https://aclanthology.org/2024.acl-long.319/},
  \DOIprefix\doi{10.18653/v1/2024.acl-long.319}.
\bibitem[{Scialom et~al.(2021)Scialom, Dray, Lamprier, Piwowarski, Staiano,
  Wang and Gallinari}]{scialom-etal-2021-questeval}
\bibinfo{author}{Scialom, T.}, \bibinfo{author}{Dray, P.A.},
  \bibinfo{author}{Lamprier, S.}, \bibinfo{author}{Piwowarski, B.},
  \bibinfo{author}{Staiano, J.}, \bibinfo{author}{Wang, A.},
  \bibinfo{author}{Gallinari, P.}, \bibinfo{year}{2021}.
\newblock \bibinfo{title}{{Q}uest{E}val: Summarization asks for fact-based
  evaluation}, in: \bibinfo{editor}{Moens, M.F.}, \bibinfo{editor}{Huang, X.},
  \bibinfo{editor}{Specia, L.}, \bibinfo{editor}{Yih, S.W.t.} (Eds.),
  \bibinfo{booktitle}{Proceedings of the 2021 Conference on Empirical Methods
  in Natural Language Processing}, \bibinfo{publisher}{Association for
  Computational Linguistics}, \bibinfo{address}{Online and Punta Cana,
  Dominican Republic}. pp. \bibinfo{pages}{6594--6604}.
\newblock \URLprefix \url{https://aclanthology.org/2021.emnlp-main.529/},
  \DOIprefix\doi{10.18653/v1/2021.emnlp-main.529}.
\bibitem[{Scir{\`e} et~al.(2024)Scir{\`e}, Ghonim and
  Navigli}]{scire-etal-2024-fenice}
\bibinfo{author}{Scir{\`e}, A.}, \bibinfo{author}{Ghonim, K.},
  \bibinfo{author}{Navigli, R.}, \bibinfo{year}{2024}.
\newblock \bibinfo{title}{{FENICE}: Factuality evaluation of summarization
  based on natural language inference and claim extraction}, in:
  \bibinfo{editor}{Ku, L.W.}, \bibinfo{editor}{Martins, A.},
  \bibinfo{editor}{Srikumar, V.} (Eds.), \bibinfo{booktitle}{Findings of the
  Association for Computational Linguistics: ACL 2024},
  \bibinfo{publisher}{Association for Computational Linguistics},
  \bibinfo{address}{Bangkok, Thailand}. pp. \bibinfo{pages}{14148--14161}.
\newblock \URLprefix \url{https://aclanthology.org/2024.findings-acl.841/},
  \DOIprefix\doi{10.18653/v1/2024.findings-acl.841}.
\bibitem[{Shao et~al.(2024)Shao, Wang, Zhu, Xu, Song, Bi, Zhang, Zhang, Li, Wu
  and Guo}]{shao2024deepseekmathpushinglimitsmathematical}
\bibinfo{author}{Shao, Z.}, \bibinfo{author}{Wang, P.}, \bibinfo{author}{Zhu,
  Q.}, \bibinfo{author}{Xu, R.}, \bibinfo{author}{Song, J.},
  \bibinfo{author}{Bi, X.}, \bibinfo{author}{Zhang, H.},
  \bibinfo{author}{Zhang, M.}, \bibinfo{author}{Li, Y.K.}, \bibinfo{author}{Wu,
  Y.}, \bibinfo{author}{Guo, D.}, \bibinfo{year}{2024}.
\newblock \bibinfo{title}{Deepseekmath: Pushing the limits of mathematical
  reasoning in open language models}.
\newblock \URLprefix \url{https://arxiv.org/abs/2402.03300},
  \href{http://arxiv.org/abs/2402.03300}{\tt arXiv:2402.03300}.
\bibitem[{Shapley(1953)}]{shapley1953value}
\bibinfo{author}{Shapley, L.S.}, \bibinfo{year}{1953}.
\newblock \bibinfo{title}{A value for n-person games}, in:
  \bibinfo{editor}{Kuhn, H.W.}, \bibinfo{editor}{Tucker, A.W.} (Eds.),
  \bibinfo{booktitle}{Contributions to the Theory of Games, Volume II}.
  \bibinfo{publisher}{Princeton University Press}, \bibinfo{address}{Princeton,
  NJ}. volume~\bibinfo{volume}{28} of \textit{\bibinfo{series}{Annals of
  Mathematics Studies}}, pp. \bibinfo{pages}{307--317}.
\newblock \DOIprefix\doi{10.1515/9781400881970-018}.
\bibitem[{Song et~al.(2024a)Song, Su, Shalyminov, Cai and
  Mansour}]{song-etal-2024-finesure}
\bibinfo{author}{Song, H.}, \bibinfo{author}{Su, H.},
  \bibinfo{author}{Shalyminov, I.}, \bibinfo{author}{Cai, J.},
  \bibinfo{author}{Mansour, S.}, \bibinfo{year}{2024}a.
\newblock \bibinfo{title}{{F}ine{S}ur{E}: Fine-grained summarization evaluation
  using {LLM}s}, in: \bibinfo{editor}{Ku, L.W.}, \bibinfo{editor}{Martins, A.},
  \bibinfo{editor}{Srikumar, V.} (Eds.), \bibinfo{booktitle}{Proceedings of the
  62nd Annual Meeting of the Association for Computational Linguistics (Volume
  1: Long Papers)}, \bibinfo{publisher}{Association for Computational
  Linguistics}, \bibinfo{address}{Bangkok, Thailand}. pp.
  \bibinfo{pages}{906--922}.
\newblock \URLprefix \url{https://aclanthology.org/2024.acl-long.51/},
  \DOIprefix\doi{10.18653/v1/2024.acl-long.51}.
\bibitem[{Song et~al.(2025)Song, Yun, Lee, Oh, Lee, Cai and
  Su}]{song-etal-2025-learning}
\bibinfo{author}{Song, H.}, \bibinfo{author}{Yun, T.}, \bibinfo{author}{Lee,
  Y.}, \bibinfo{author}{Oh, J.}, \bibinfo{author}{Lee, G.},
  \bibinfo{author}{Cai, J.}, \bibinfo{author}{Su, H.}, \bibinfo{year}{2025}.
\newblock \bibinfo{title}{Learning to summarize from {LLM}-generated feedback},
  in: \bibinfo{editor}{Chiruzzo, L.}, \bibinfo{editor}{Ritter, A.},
  \bibinfo{editor}{Wang, L.} (Eds.), \bibinfo{booktitle}{Proceedings of the
  2025 Conference of the Nations of the Americas Chapter of the Association for
  Computational Linguistics: Human Language Technologies (Volume 1: Long
  Papers)}, \bibinfo{publisher}{Association for Computational Linguistics},
  \bibinfo{address}{Albuquerque, New Mexico}. pp. \bibinfo{pages}{835--857}.
\newblock \URLprefix \url{https://aclanthology.org/2025.naacl-long.38/},
  \DOIprefix\doi{10.18653/v1/2025.naacl-long.38}.
\bibitem[{Song et~al.(2026)Song, Liu, Li, Sun, Fu, Chen and Cao}]{11463162}
\bibinfo{author}{Song, J.}, \bibinfo{author}{Liu, Y.}, \bibinfo{author}{Li,
  D.}, \bibinfo{author}{Sun, Y.}, \bibinfo{author}{Fu, S.},
  \bibinfo{author}{Chen, S.}, \bibinfo{author}{Cao, Y.}, \bibinfo{year}{2026}.
\newblock \bibinfo{title}{Balancing rewards in text summarization:
  Multi-objective reinforcement learning via hypervolume optimization}, in:
  \bibinfo{booktitle}{ICASSP 2026 - 2026 IEEE International Conference on
  Acoustics, Speech and Signal Processing (ICASSP)}, pp.
  \bibinfo{pages}{16777--16781}.
\newblock \DOIprefix\doi{10.1109/ICASSP55912.2026.11463162}.
\bibitem[{Song et~al.(2024b)Song, Kim and Iyyer}]{song-etal-2024-veriscore}
\bibinfo{author}{Song, Y.}, \bibinfo{author}{Kim, Y.}, \bibinfo{author}{Iyyer,
  M.}, \bibinfo{year}{2024}b.
\newblock \bibinfo{title}{{V}eri{S}core: Evaluating the factuality of
  verifiable claims in long-form text generation}, in:
  \bibinfo{editor}{Al-Onaizan, Y.}, \bibinfo{editor}{Bansal, M.},
  \bibinfo{editor}{Chen, Y.N.} (Eds.), \bibinfo{booktitle}{Findings of the
  Association for Computational Linguistics: EMNLP 2024},
  \bibinfo{publisher}{Association for Computational Linguistics},
  \bibinfo{address}{Miami, Florida, USA}. pp. \bibinfo{pages}{9447--9474}.
\newblock \URLprefix \url{https://aclanthology.org/2024.findings-emnlp.552/},
  \DOIprefix\doi{10.18653/v1/2024.findings-emnlp.552}.
\bibitem[{Stiennon et~al.(2020)Stiennon, Ouyang, Wu, Ziegler, Lowe, Voss,
  Radford, Amodei and Christiano}]{NEURIPS2020_1f89885d}
\bibinfo{author}{Stiennon, N.}, \bibinfo{author}{Ouyang, L.},
  \bibinfo{author}{Wu, J.}, \bibinfo{author}{Ziegler, D.},
  \bibinfo{author}{Lowe, R.}, \bibinfo{author}{Voss, C.},
  \bibinfo{author}{Radford, A.}, \bibinfo{author}{Amodei, D.},
  \bibinfo{author}{Christiano, P.F.}, \bibinfo{year}{2020}.
\newblock \bibinfo{title}{Learning to summarize with human feedback}, in:
  \bibinfo{editor}{Larochelle, H.}, \bibinfo{editor}{Ranzato, M.},
  \bibinfo{editor}{Hadsell, R.}, \bibinfo{editor}{Balcan, M.},
  \bibinfo{editor}{Lin, H.} (Eds.), \bibinfo{booktitle}{Advances in Neural
  Information Processing Systems}, \bibinfo{publisher}{Curran Associates,
  Inc.}. pp. \bibinfo{pages}{3008--3021}.
\newblock \URLprefix
  \url{https://proceedings.neurips.cc/paper_files/paper/2020/file/1f89885d556929e98d3ef9b86448f951-Paper.pdf}.
\bibitem[{Tang et~al.(2024a)Tang, Laban and Durrett}]{tang-etal-2024-minicheck}
\bibinfo{author}{Tang, L.}, \bibinfo{author}{Laban, P.},
  \bibinfo{author}{Durrett, G.}, \bibinfo{year}{2024}a.
\newblock \bibinfo{title}{{M}ini{C}heck: Efficient fact-checking of {LLM}s on
  grounding documents}, in: \bibinfo{editor}{Al-Onaizan, Y.},
  \bibinfo{editor}{Bansal, M.}, \bibinfo{editor}{Chen, Y.N.} (Eds.),
  \bibinfo{booktitle}{Proceedings of the 2024 Conference on Empirical Methods
  in Natural Language Processing}, \bibinfo{publisher}{Association for
  Computational Linguistics}, \bibinfo{address}{Miami, Florida, USA}. pp.
  \bibinfo{pages}{8818--8847}.
\newblock \URLprefix \url{https://aclanthology.org/2024.emnlp-main.499/},
  \DOIprefix\doi{10.18653/v1/2024.emnlp-main.499}.
\bibitem[{Tang et~al.(2024b)Tang, Shalyminov, Wong, Burnsky, Vincent, Yang,
  Singh, Feng, Song, Su, Sun, Zhang, Mansour and
  McKeown}]{tang-etal-2024-tofueval}
\bibinfo{author}{Tang, L.}, \bibinfo{author}{Shalyminov, I.},
  \bibinfo{author}{Wong, A.}, \bibinfo{author}{Burnsky, J.},
  \bibinfo{author}{Vincent, J.}, \bibinfo{author}{Yang, Y.},
  \bibinfo{author}{Singh, S.}, \bibinfo{author}{Feng, S.},
  \bibinfo{author}{Song, H.}, \bibinfo{author}{Su, H.}, \bibinfo{author}{Sun,
  L.}, \bibinfo{author}{Zhang, Y.}, \bibinfo{author}{Mansour, S.},
  \bibinfo{author}{McKeown, K.}, \bibinfo{year}{2024}b.
\newblock \bibinfo{title}{{T}ofu{E}val: Evaluating hallucinations of {LLM}s on
  topic-focused dialogue summarization}, in: \bibinfo{editor}{Duh, K.},
  \bibinfo{editor}{Gomez, H.}, \bibinfo{editor}{Bethard, S.} (Eds.),
  \bibinfo{booktitle}{Proceedings of the 2024 Conference of the North American
  Chapter of the Association for Computational Linguistics: Human Language
  Technologies (Volume 1: Long Papers)}, \bibinfo{publisher}{Association for
  Computational Linguistics}, \bibinfo{address}{Mexico City, Mexico}. pp.
  \bibinfo{pages}{4455--4480}.
\newblock \URLprefix \url{https://aclanthology.org/2024.naacl-long.251/},
  \DOIprefix\doi{10.18653/v1/2024.naacl-long.251}.
\bibitem[{Wan et~al.(2024)Wan, Sinha, Iyer, Celikyilmaz, Bansal and
  Pasunuru}]{wan-etal-2024-acueval}
\bibinfo{author}{Wan, D.}, \bibinfo{author}{Sinha, K.}, \bibinfo{author}{Iyer,
  S.}, \bibinfo{author}{Celikyilmaz, A.}, \bibinfo{author}{Bansal, M.},
  \bibinfo{author}{Pasunuru, R.}, \bibinfo{year}{2024}.
\newblock \bibinfo{title}{{ACUE}val: Fine-grained hallucination evaluation and
  correction for abstractive summarization}, in: \bibinfo{editor}{Ku, L.W.},
  \bibinfo{editor}{Martins, A.}, \bibinfo{editor}{Srikumar, V.} (Eds.),
  \bibinfo{booktitle}{Findings of the Association for Computational
  Linguistics: ACL 2024}, \bibinfo{publisher}{Association for Computational
  Linguistics}, \bibinfo{address}{Bangkok, Thailand}. pp.
  \bibinfo{pages}{10036--10056}.
\newblock \URLprefix \url{https://aclanthology.org/2024.findings-acl.597/},
  \DOIprefix\doi{10.18653/v1/2024.findings-acl.597}.
\bibitem[{Wang et~al.(2020)Wang, Cho and Lewis}]{wang-etal-2020-asking}
\bibinfo{author}{Wang, A.}, \bibinfo{author}{Cho, K.}, \bibinfo{author}{Lewis,
  M.}, \bibinfo{year}{2020}.
\newblock \bibinfo{title}{Asking and answering questions to evaluate the
  factual consistency of summaries}, in: \bibinfo{editor}{Jurafsky, D.},
  \bibinfo{editor}{Chai, J.}, \bibinfo{editor}{Schluter, N.},
  \bibinfo{editor}{Tetreault, J.} (Eds.), \bibinfo{booktitle}{Proceedings of
  the 58th Annual Meeting of the Association for Computational Linguistics},
  \bibinfo{publisher}{Association for Computational Linguistics},
  \bibinfo{address}{Online}. pp. \bibinfo{pages}{5008--5020}.
\newblock \URLprefix \url{https://aclanthology.org/2020.acl-main.450/},
  \DOIprefix\doi{10.18653/v1/2020.acl-main.450}.
\bibitem[{Wu et~al.(2023)Wu, Hu, Shi, Dziri, Suhr, Ammanabrolu, Smith,
  Ostendorf and Hajishirzi}]{NEURIPS2023_b8c90b65}
\bibinfo{author}{Wu, Z.}, \bibinfo{author}{Hu, Y.}, \bibinfo{author}{Shi, W.},
  \bibinfo{author}{Dziri, N.}, \bibinfo{author}{Suhr, A.},
  \bibinfo{author}{Ammanabrolu, P.}, \bibinfo{author}{Smith, N.},
  \bibinfo{author}{Ostendorf, M.}, \bibinfo{author}{Hajishirzi, H.},
  \bibinfo{year}{2023}.
\newblock \bibinfo{title}{Fine-grained human feedback gives better rewards for
  language model training}, in: \bibinfo{editor}{Oh, A.},
  \bibinfo{editor}{Naumann, T.}, \bibinfo{editor}{Globerson, A.},
  \bibinfo{editor}{Saenko, K.}, \bibinfo{editor}{Hardt, M.},
  \bibinfo{editor}{Levine, S.} (Eds.), \bibinfo{booktitle}{Advances in Neural
  Information Processing Systems}, \bibinfo{publisher}{Curran Associates,
  Inc.}. pp. \bibinfo{pages}{59008--59033}.
\newblock \URLprefix
  \url{https://proceedings.neurips.cc/paper_files/paper/2023/file/b8c90b65739ae8417e61eadb521f63d5-Paper-Conference.pdf},
  \DOIprefix\doi{10.52202/075280-2574}.
\bibitem[{Yang et~al.(2024)Yang, Yoon, Kim and Lee}]{yang-etal-2024-fizz}
\bibinfo{author}{Yang, J.}, \bibinfo{author}{Yoon, S.}, \bibinfo{author}{Kim,
  B.}, \bibinfo{author}{Lee, H.}, \bibinfo{year}{2024}.
\newblock \bibinfo{title}{{FIZZ}: Factual inconsistency detection by zoom-in
  summary and zoom-out document}, in: \bibinfo{editor}{Al-Onaizan, Y.},
  \bibinfo{editor}{Bansal, M.}, \bibinfo{editor}{Chen, Y.N.} (Eds.),
  \bibinfo{booktitle}{Proceedings of the 2024 Conference on Empirical Methods
  in Natural Language Processing}, \bibinfo{publisher}{Association for
  Computational Linguistics}, \bibinfo{address}{Miami, Florida, USA}. pp.
  \bibinfo{pages}{30--45}.
\newblock \URLprefix \url{https://aclanthology.org/2024.emnlp-main.3/},
  \DOIprefix\doi{10.18653/v1/2024.emnlp-main.3}.
\bibitem[{Yang et~al.(2023)Yang, Zhang, Xia, Feng, Xiong and
  Zhou}]{NEURIPS2023_4d4a3b6a}
\bibinfo{author}{Yang, S.}, \bibinfo{author}{Zhang, S.}, \bibinfo{author}{Xia,
  C.}, \bibinfo{author}{Feng, Y.}, \bibinfo{author}{Xiong, C.},
  \bibinfo{author}{Zhou, M.}, \bibinfo{year}{2023}.
\newblock \bibinfo{title}{Preference-grounded token-level guidance for language
  model fine-tuning}, in: \bibinfo{editor}{Oh, A.}, \bibinfo{editor}{Naumann,
  T.}, \bibinfo{editor}{Globerson, A.}, \bibinfo{editor}{Saenko, K.},
  \bibinfo{editor}{Hardt, M.}, \bibinfo{editor}{Levine, S.} (Eds.),
  \bibinfo{booktitle}{Advances in Neural Information Processing Systems},
  \bibinfo{publisher}{Curran Associates, Inc.}. pp.
  \bibinfo{pages}{24466--24496}.
\newblock \URLprefix
  \url{https://proceedings.neurips.cc/paper_files/paper/2023/file/4d4a3b6a34332d80349137bcc98164a5-Paper-Conference.pdf},
  \DOIprefix\doi{10.52202/075280-1064}.
\bibitem[{Yoon et~al.(2024)Yoon, Yoon, Eom, Han, Nam, Jo, On, Hasegawa-Johnson,
  Kim and Yoo}]{yoon-etal-2024-tlcr}
\bibinfo{author}{Yoon, E.}, \bibinfo{author}{Yoon, H.S.}, \bibinfo{author}{Eom,
  S.}, \bibinfo{author}{Han, G.}, \bibinfo{author}{Nam, D.},
  \bibinfo{author}{Jo, D.}, \bibinfo{author}{On, K.W.},
  \bibinfo{author}{Hasegawa-Johnson, M.}, \bibinfo{author}{Kim, S.},
  \bibinfo{author}{Yoo, C.}, \bibinfo{year}{2024}.
\newblock \bibinfo{title}{{TLCR}: Token-level continuous reward for
  fine-grained reinforcement learning from human feedback}, in:
  \bibinfo{editor}{Ku, L.W.}, \bibinfo{editor}{Martins, A.},
  \bibinfo{editor}{Srikumar, V.} (Eds.), \bibinfo{booktitle}{Findings of the
  Association for Computational Linguistics: ACL 2024},
  \bibinfo{publisher}{Association for Computational Linguistics},
  \bibinfo{address}{Bangkok, Thailand}. pp. \bibinfo{pages}{14969--14981}.
\newblock \URLprefix \url{https://aclanthology.org/2024.findings-acl.889/},
  \DOIprefix\doi{10.18653/v1/2024.findings-acl.889}.
\bibitem[{Yuan et~al.(2021)Yuan, Neubig and Liu}]{NEURIPS2021_e4d2b6e6}
\bibinfo{author}{Yuan, W.}, \bibinfo{author}{Neubig, G.}, \bibinfo{author}{Liu,
  P.}, \bibinfo{year}{2021}.
\newblock \bibinfo{title}{Bartscore: Evaluating generated text as text
  generation}, in: \bibinfo{editor}{Ranzato, M.}, \bibinfo{editor}{Beygelzimer,
  A.}, \bibinfo{editor}{Dauphin, Y.}, \bibinfo{editor}{Liang, P.},
  \bibinfo{editor}{Vaughan, J.W.} (Eds.), \bibinfo{booktitle}{Advances in
  Neural Information Processing Systems}, \bibinfo{publisher}{Curran
  Associates, Inc.}. pp. \bibinfo{pages}{27263--27277}.
\newblock \URLprefix
  \url{https://proceedings.neurips.cc/paper_files/paper/2021/file/e4d2b6e6fdeca3e60e0f1a62fee3d9dd-Paper.pdf}.
\bibitem[{Zha et~al.(2023)Zha, Yang, Li and Hu}]{zha-etal-2023-alignscore}
\bibinfo{author}{Zha, Y.}, \bibinfo{author}{Yang, Y.}, \bibinfo{author}{Li,
  R.}, \bibinfo{author}{Hu, Z.}, \bibinfo{year}{2023}.
\newblock \bibinfo{title}{{A}lign{S}core: Evaluating factual consistency with a
  unified alignment function}, in: \bibinfo{editor}{Rogers, A.},
  \bibinfo{editor}{Boyd-Graber, J.}, \bibinfo{editor}{Okazaki, N.} (Eds.),
  \bibinfo{booktitle}{Proceedings of the 61st Annual Meeting of the Association
  for Computational Linguistics (Volume 1: Long Papers)},
  \bibinfo{publisher}{Association for Computational Linguistics},
  \bibinfo{address}{Toronto, Canada}. pp. \bibinfo{pages}{11328--11348}.
\newblock \URLprefix \url{https://aclanthology.org/2023.acl-long.634/},
  \DOIprefix\doi{10.18653/v1/2023.acl-long.634}.
\bibitem[{Zhang et~al.(2025)Zhang, Yu and Zhang}]{10.1145/3731445}
\bibinfo{author}{Zhang, H.}, \bibinfo{author}{Yu, P.S.},
  \bibinfo{author}{Zhang, J.}, \bibinfo{year}{2025}.
\newblock \bibinfo{title}{A systematic survey of text summarization: From
  statistical methods to large language models}.
\newblock \bibinfo{journal}{ACM Comput. Surv.} \bibinfo{volume}{57}.
\newblock \URLprefix \url{https://doi.org/10.1145/3731445},
  \DOIprefix\doi{10.1145/3731445}.
\bibitem[{Zhang et~al.(2020)Zhang, Kishore, Wu, Weinberger and
  Artzi}]{zhang2020bertscoreevaluatingtextgeneration}
\bibinfo{author}{Zhang, T.}, \bibinfo{author}{Kishore, V.},
  \bibinfo{author}{Wu, F.}, \bibinfo{author}{Weinberger, K.Q.},
  \bibinfo{author}{Artzi, Y.}, \bibinfo{year}{2020}.
\newblock \bibinfo{title}{Bertscore: Evaluating text generation with bert}.
\newblock \URLprefix \url{https://arxiv.org/abs/1904.09675},
  \href{http://arxiv.org/abs/1904.09675}{\tt arXiv:1904.09675}.
\bibitem[{Zhanghui et~al.(2026)Zhanghui, Wentao, Yuzhong and
  Yixin}]{ZHANGHUI2026101958}
\bibinfo{author}{Zhanghui, L.}, \bibinfo{author}{Wentao, Z.},
  \bibinfo{author}{Yuzhong, C.}, \bibinfo{author}{Yixin, L.},
  \bibinfo{year}{2026}.
\newblock \bibinfo{title}{Dialogue summarization with topic enhancement and
  factual consistency contrast}.
\newblock \bibinfo{journal}{Computer Speech \& Language} \bibinfo{volume}{100},
  \bibinfo{pages}{101958}.
\newblock \URLprefix
  \url{https://www.sciencedirect.com/science/article/pii/S0885230826000215},
  \DOIprefix\doi{https://doi.org/10.1016/j.csl.2026.101958}.
\bibitem[{Zhong et~al.(2022)Zhong, Liu, Yin, Mao, Jiao, Liu, Zhu, Ji and
  Han}]{zhong-etal-2022-towards}
\bibinfo{author}{Zhong, M.}, \bibinfo{author}{Liu, Y.}, \bibinfo{author}{Yin,
  D.}, \bibinfo{author}{Mao, Y.}, \bibinfo{author}{Jiao, Y.},
  \bibinfo{author}{Liu, P.}, \bibinfo{author}{Zhu, C.}, \bibinfo{author}{Ji,
  H.}, \bibinfo{author}{Han, J.}, \bibinfo{year}{2022}.
\newblock \bibinfo{title}{Towards a unified multi-dimensional evaluator for
  text generation}, in: \bibinfo{booktitle}{Proceedings of the 2022 Conference
  on Empirical Methods in Natural Language Processing},
  \bibinfo{publisher}{Association for Computational Linguistics}. pp.
  \bibinfo{pages}{2023--2038}.
\newblock \URLprefix \url{https://aclanthology.org/2022.emnlp-main.131/},
  \DOIprefix\doi{10.18653/v1/2022.emnlp-main.131}.
\bibitem[{Zhong et~al.(2021)Zhong, Yin, Yu, Zaidi, Mutuma, Jha, Awadallah,
  Celikyilmaz, Liu, Qiu and Radev}]{zhong-etal-2021-qmsum}
\bibinfo{author}{Zhong, M.}, \bibinfo{author}{Yin, D.}, \bibinfo{author}{Yu,
  T.}, \bibinfo{author}{Zaidi, A.}, \bibinfo{author}{Mutuma, M.},
  \bibinfo{author}{Jha, R.}, \bibinfo{author}{Awadallah, A.H.},
  \bibinfo{author}{Celikyilmaz, A.}, \bibinfo{author}{Liu, Y.},
  \bibinfo{author}{Qiu, X.}, \bibinfo{author}{Radev, D.}, \bibinfo{year}{2021}.
\newblock \bibinfo{title}{{QMS}um: A new benchmark for query-based multi-domain
  meeting summarization}, in: \bibinfo{editor}{Toutanova, K.},
  \bibinfo{editor}{Rumshisky, A.}, \bibinfo{editor}{Zettlemoyer, L.},
  \bibinfo{editor}{Hakkani-Tur, D.}, \bibinfo{editor}{Beltagy, I.},
  \bibinfo{editor}{Bethard, S.}, \bibinfo{editor}{Cotterell, R.},
  \bibinfo{editor}{Chakraborty, T.}, \bibinfo{editor}{Zhou, Y.} (Eds.),
  \bibinfo{booktitle}{Proceedings of the 2021 Conference of the North American
  Chapter of the Association for Computational Linguistics: Human Language
  Technologies}, \bibinfo{publisher}{Association for Computational
  Linguistics}, \bibinfo{address}{Online}. pp. \bibinfo{pages}{5905--5921}.
\newblock \URLprefix \url{https://aclanthology.org/2021.naacl-main.472/},
  \DOIprefix\doi{10.18653/v1/2021.naacl-main.472}.
\bibitem[{Zhou et~al.(2023)Zhou, Li, Cheng, Liang, Zhu, Zhai and
  Li}]{zhou-etal-2023-multi}
\bibinfo{author}{Zhou, W.}, \bibinfo{author}{Li, G.}, \bibinfo{author}{Cheng,
  X.}, \bibinfo{author}{Liang, X.}, \bibinfo{author}{Zhu, J.},
  \bibinfo{author}{Zhai, F.}, \bibinfo{author}{Li, Z.}, \bibinfo{year}{2023}.
\newblock \bibinfo{title}{Multi-stage pre-training enhanced by {C}hat{GPT} for
  multi-scenario multi-domain dialogue summarization}, in:
  \bibinfo{editor}{Bouamor, H.}, \bibinfo{editor}{Pino, J.},
  \bibinfo{editor}{Bali, K.} (Eds.), \bibinfo{booktitle}{Findings of the
  Association for Computational Linguistics: EMNLP 2023},
  \bibinfo{publisher}{Association for Computational Linguistics},
  \bibinfo{address}{Singapore}. pp. \bibinfo{pages}{6893--6908}.
\newblock \URLprefix \url{https://aclanthology.org/2023.findings-emnlp.460/},
  \DOIprefix\doi{10.18653/v1/2023.findings-emnlp.460}.
\bibitem[{Zhou et~al.(2026)Zhou, Li, Zhu, Cheng, Zhai and
  Li}]{zhou2026largescalemultidimensionalempiricalstudy}
\bibinfo{author}{Zhou, W.}, \bibinfo{author}{Li, G.}, \bibinfo{author}{Zhu,
  J.}, \bibinfo{author}{Cheng, X.}, \bibinfo{author}{Zhai, F.},
  \bibinfo{author}{Li, Z.}, \bibinfo{year}{2026}.
\newblock \bibinfo{title}{A large-scale multi-dimensional empirical study of
  llms for conversation summarization}.
\newblock \URLprefix \url{https://arxiv.org/abs/2606.15974},
  \href{http://arxiv.org/abs/2606.15974}{\tt arXiv:2606.15974}.
\bibitem[{Zhou et~al.(2025)Zhou, Zhu, Li, Cheng, Liang, Zhai and
  Li}]{zhou-etal-2025-talking}
\bibinfo{author}{Zhou, W.}, \bibinfo{author}{Zhu, J.}, \bibinfo{author}{Li,
  G.}, \bibinfo{author}{Cheng, X.}, \bibinfo{author}{Liang, X.},
  \bibinfo{author}{Zhai, F.}, \bibinfo{author}{Li, Z.}, \bibinfo{year}{2025}.
\newblock \bibinfo{title}{What are they talking about? a benchmark of
  knowledge-grounded discussion summarization}, in: \bibinfo{editor}{Inui, K.},
  \bibinfo{editor}{Sakti, S.}, \bibinfo{editor}{Wang, H.},
  \bibinfo{editor}{Wong, D.F.}, \bibinfo{editor}{Bhattacharyya, P.},
  \bibinfo{editor}{Banerjee, B.}, \bibinfo{editor}{Ekbal, A.},
  \bibinfo{editor}{Chakraborty, T.}, \bibinfo{editor}{Singh, D.P.} (Eds.),
  \bibinfo{booktitle}{Proceedings of the 14th International Joint Conference on
  Natural Language Processing and the 4th Conference of the Asia-Pacific
  Chapter of the Association for Computational Linguistics},
  \bibinfo{publisher}{The Asian Federation of Natural Language Processing and
  The Association for Computational Linguistics}, \bibinfo{address}{Mumbai,
  India}. pp. \bibinfo{pages}{2172--2191}.
\newblock \URLprefix \url{https://aclanthology.org/2025.ijcnlp-long.118/},
  \DOIprefix\doi{10.18653/v1/2025.ijcnlp-long.118}.

\end{thebibliography}
\end{document}